\documentclass[letterpaper]{article}%
\usepackage{aaai2027}%
\nocopyright%
\usepackage[hyphens]{url}%
\usepackage{graphicx}%
\usepackage{natbib}%
\usepackage{caption}%
\usepackage{algorithm}
\usepackage{algorithmic}
\usepackage{bm}
\usepackage{amsmath,amssymb,amsthm}
\usepackage{tikz}\usetikzlibrary{positioning,arrows.meta,fit,backgrounds,calc}
\DeclareMathOperator*{\dargsort}{argsort^{\downarrow}}
\newtheorem{proposition}{Proposition}
\newtheorem{lemma}{Lemma}
\newtheorem{assumption}{Assumption}
\usepackage{newfloat}
\usepackage{listings}
\DeclareCaptionStyle{ruled}{labelfont=normalfont,labelsep=colon,strut=off}%
\floatstyle{ruled}
\newfloat{listing}{tb}{lst}{}
\floatname{listing}{Listing}

\usepackage{booktabs}

\newif\ifsupplement
\supplementtrue%
\ifsupplement
  \newcommand{\appref}[2]{Appendix~\ref{#1}}
\else
  \newcommand{\appref}[2]{Appendix~#2}
\fi

\title{NovaRank: A Cross-Attention Model for Zero-Shot Disease-Gene Prioritization}
\author{
    Chathura J. Gamage,
    Asela Hevapathige,
    Yu Xia,
    Sachith Seneviratne,
    Saman Halgamuge
}
\affiliations{
    The University of Melbourne
}

\begin{document}

\maketitle

\begingroup
\renewcommand\thefootnote{}\footnotetext{Accepted to AAAI-27 Main Technical Track. This extended version includes the full appendix.}%
\addtocounter{footnote}{-1}%
\endgroup

\begin{abstract}
Prioritizing candidate genes is an important step in identifying disease-causing genes. While existing machine learning methods effectively learn disease-specific patterns, they require known disease genes and are trained per disease. Consequently, such methods fail on new or under-investigated diseases that lack this data. We therefore study zero-shot disease-gene prioritization, ranking genes for diseases the trained model has never encountered. NovaRank uses a disease-conditioned cross-attention model trained with a set-level contrastive objective on positive-unlabeled data. During training on well-studied diseases, the model learns to map a disease's clinical nature to the general mechanisms of genes. At inference, given only a short clinical description of a new disease, the model performs disease-specific prioritization. Evaluated over ten repeated holdouts, our model leads all methods whose zero-shot status is verifiable on whole-list AUPRC and on the Recall@100 shortlist, and the top $1\%$ of its ranking is $16.7\times$ enriched for known disease-associated genes on diseases the model has never seen, and $24.5\times$ on diseases it has. Permutation and cross-disease specificity controls confirm the shortlists are disease-specific, and Gene Ontology enrichment shows they are aligned with disease-appropriate biology.

\end{abstract}

\section{Introduction}
Identifying which genes underlie a genetic disease is a foundational step in genomics~\cite{moreau2012computational},
guiding variant interpretation~\cite{richards2015standards}, drug-target discovery~\cite{nelson2015}, and the
design of diagnostic gene panels~\cite{martin2019panelapp}. Because
experimentally validating genes is expensive and time-consuming across the many complex protein-coding genes~\cite{salzberg2018open}, computational prioritization by likely relevance has become essential for concentrating effort on the most promising candidates~\cite{moreau2012computational,zolotareva2019survey}.

Data-driven machine learning methods are the state of the art for gene prioritization, learning patterns in gene attributes to rank candidate genes~\cite{emogi,mantis,speos}. However, because these models require a disease's already-known disease genes as training examples, they are trained one disease at a time and do not generalize to new diseases. Other traditional approaches face a similar bottleneck, relying on extensively curated mappings between disease and gene phenotype profiles that newly described diseases naturally lack. Either way, existing methods demand pre-existing knowledge that a new or under-investigated disease does not yet have, which is exactly the setting where prioritization is most valuable.

\begin{figure}
    \centering
    \includegraphics[width=1\linewidth]{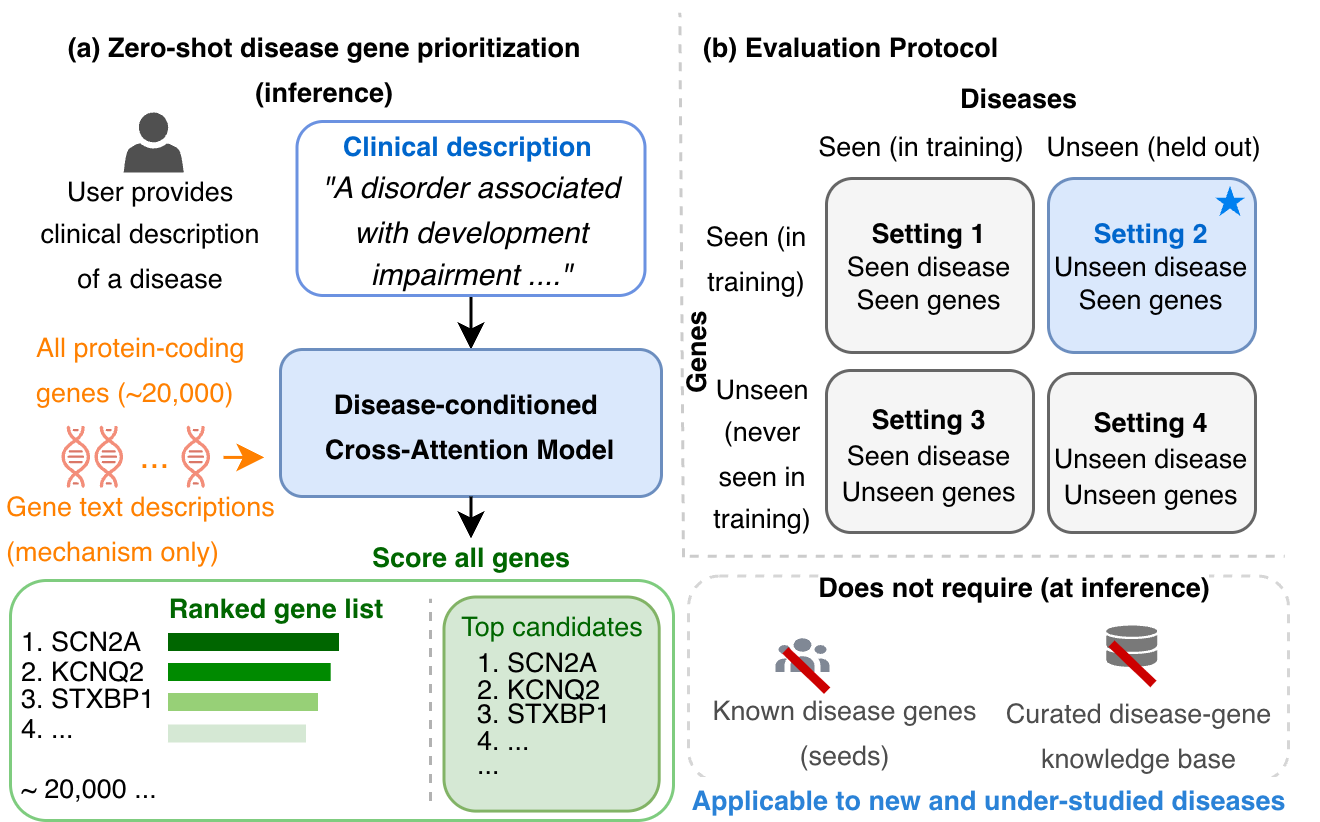}
    \caption{NovaRank overview. (a)~From text alone, with no example genes, curated disease-gene data, or per-disease training, the model ranks all $17{,}644$ genes. (b)~Evaluation grid; Setting~2 (unseen disease) is our primary setting.}
    \label{fig:overview}
\end{figure}

We therefore study \emph{zero-shot} disease-gene prioritization: a single trained model ranks genes for a disease it has never seen, needing only a free-text clinical description of the disease, with no known genes, no structured ontology profile, and no per-disease retraining. Instead of learning one disease at a time, the model learns across many well-studied diseases how a gene's mechanistic properties (pathway memberships, biological processes, and molecular functions) relate to a disease's clinical presentation. It then applies that relation to diseases it has not seen. In practice, a user provides a short clinical description and receives a ranked shorlist of candidate genes (Fig.~\ref{fig:overview}a).

Our approach, NovaRank, treats the clinical description as a \emph{query} and the genes as the material being queried. A single cross-attention layer embeds the disease text into a query vector and each gene's mechanistic description into a key; the attention weight a gene receives \emph{is} its score (Fig.~\ref{fig:overview}a). Since the model is not fitted on a specific disease and disease information enters only as a condition, it is capable of ranking genes for a new disease it has never seen in training.

 Zero-shot claims in this area are hard to verify, so we hold the evaluation to a standard that can be audited: gene text restricted to mechanism and naming no disease, a four-way grid over seen and unseen diseases \emph{and} genes (Fig.~\ref{fig:overview}b), and ten repeated holdouts. A disease with reliably established disease genes is no longer under-investigated, so ground truth exists only where the motivating problem has already been solved. Holding out a well-characterized disease is therefore the closest available proxy. Under that protocol, the top $1\%$ of NovaRank's ranking is $16.7\times$ enriched for known disease-associated genes on diseases it has never seen.

\paragraph{Contributions.}
\begin{itemize}
\item We propose, to our knowledge, the first learned zero-shot disease-gene prioritizer that ranks the entire genome from a free-text clinical description. By casting the problem as disease-conditioned ranking via cross-attention, our model needs no per-disease training, seed genes, or curated disease-gene knowledge at inference.
\item We introduce a theoretically grounded "bag of genes" concept that enables cross-attention architecture and a contrastive objective. We prove that it supplies the set structure needed to prevent attention degeneracy while respecting the uncertainty of Positive-Unlabeled data.
\item We establish a rigorous, leakage-controlled evaluation protocol, demonstrating that our model learns a disease nature to gene mechanism mapping that generalizes to both unseen diseases and unseen genes, and that this holds with gene symbols and disease names removed and with whole disease families held out.
\end{itemize}

\section{Related Work}
\label{sec:related}

We organize prior work by the inputs each method requires for the target disease, which determines both its applicability to a new disease and whether its zero-shot claims can be strictly verified. To the best of our knowledge, ours is the first learned zero-shot prioritizer that works from free clinical text and ranks the whole gene universe.

\paragraph{Methods requiring disease-specific priors.}
Most prioritizers depend on pre-existing knowledge of the target disease. Network propagation and functional-enrichment methods~\cite{kohler2008walking, tranchevent2016candidate, toppgene} rely on the ``guilt by association'' principle~\cite{oliver2000guilt}, requiring already-known seed genes as starting points. Supervised approaches~\cite{emogi, mantis, speos, kiml, kolosov2021prioritization}, including deep models that bypass explicit seeds~\cite{deepgeneprior}, still train per disease, and knowledge-graph methods require the target disease to already exist as a curated node~\cite{koksal2026disgeneformer, txgnn}. A new disease offers neither known disease genes nor training data, so these are incompatible with the zero-shot setting.

\paragraph{Methods requiring curated phenotype profiles.}
Phenotype-driven prioritizers (Phenolyzer~\cite{phenolyzer}, Phen2Gene~\cite{phen2gene}, GADO~\cite{gado}, HPO-overlap~\cite{hpo}) match a disease's curated Human Phenotype Ontology (HPO) profile against per-gene profiles, requiring structured annotation on both sides; coverage is skewed toward well-characterized entities~\cite{stoeger2018, haynes2018, hpo}. However, as an HPO profile for a disease can be prepared even without seed genes, we compare against them.

\paragraph{Zero-shot text and LLM baselines.}
Information retrieval (IR) algorithms (TF-IDF~\cite{tfidf}, BM25~\cite{bm25}, and SentenceBERT~\cite{sentencebert}) can rank genes by matching their descriptions directly to the clinical query. Requiring no seeds or retraining, they serve as our primary verifiable zero-shot baselines. Large language models (LLMs) can also prioritize genes from free text, with GPT-4 establishing state-of-the-art diagnostic baseline performance~\cite{kim2024assessing}. Yet, they cannot be certified as strictly zero-shot because their large training corpora leak information for held-out diseases.

\paragraph{Our Novelty.} Our individual components are standard: a general-domain sentence-transformer encoder~\cite{minilm, sentencebert}, scaled dot-product attention~\cite{vaswani2017attention}, a multiple-instance learning (MIL) formulation~\cite{milattention}, and positive-unlabeled supervision~\cite{pulearning}. At inference the scorer is a two-tower bilinear form trained with hard negatives mined from other queries' positives, both standard in dense retrieval~\cite{dpr, ance} and neither claimed as novel here; what those methods assume and we lack is labelled query--passage relevance, our labels being positive-unlabeled and defined only over a gene \emph{set}. The contribution lies in their combination with our proposed "Bag of Genes" concept. The disease query attends over the genes in the bag and scores each gene. The same genes are ranked differently for each target disease. In attention-based MIL~\cite{milattention} the query is instead a learned vector shared across all bags and instances, and so cannot vary with the target; it also needs negative bags, which PU data lacks. Our $-$conditioning ablation (Sec.~\ref{sec:ablations}) reduces NovaRank to exactly such a fixed learned query, and zero-shot FE@1\% falls from $16.7\times$ to $11.3\times$.

\section{Method}
\label{sec:method}

\begin{figure*}[t]
    \centering
    \includegraphics[width=1\linewidth]{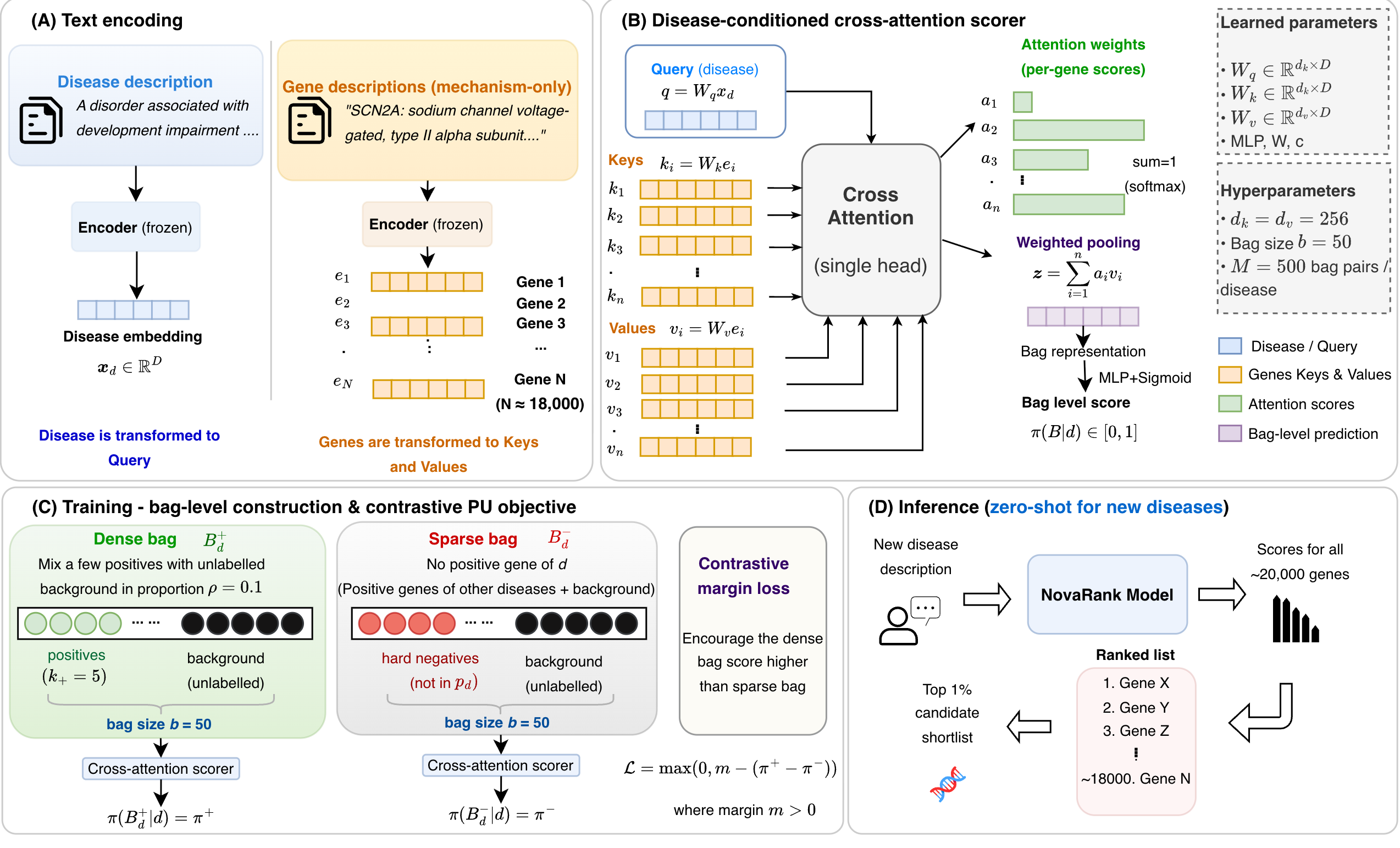}
    \caption{Architecture of NovaRank. \textbf{(A)}~A frozen sentence encoder maps the clinical disease
    description to a query vector and each gene's mechanism-only text to a key and a value.
    \textbf{(B)}~A single cross-attention head scores the genes in a bag against the disease query; the
    attention weights are the per-gene scores and also pool the values into a bag-level statistic
    $\pi(B\mid d)$. \textbf{(C)}~Training contrasts a dense bag, seeded with known positives, against a
    sparse bag whose hard negatives are other diseases' positives, under a margin loss.
    \textbf{(D)}~At inference the entire gene universe is scored as one bag and returned as a ranked
    shortlist.}
    \label{fig:arch}
\end{figure*}

We cast gene prioritization as \emph{disease-conditioned ranking}: given only free text describing
a disease, score every gene in a fixed universe $\mathcal{G}=\{g_1,\dots,g_N\}$
($N{=}17{,}644$) and return them ordered so that genes more likely to be associated with the
query disease rank higher, with no curated disease-gene knowledge used at inference. The scorer is a single disease-conditioned cross-attention layer, trained with a
bag-level contrastive multiple-instance objective on weak positive--unlabeled (PU) labels.
Figure~\ref{fig:arch} gives an overview; \appref{sec:algorithm}{B} gives the full procedure as
pseudocode and \appref{sec:proofs}{A} the proofs.

\subsection{Problem formulation}
\label{sec:formulation}

Let $\mathcal{D}=\mathcal{D}_{\mathrm{tr}}\cup\mathcal{D}_{\mathrm{te}}$ partition diseases into
training and held-out (zero-shot) sets. Each disease $d$ has text $T_d$ and a positive gene set
$\mathcal{P}_d\subset\mathcal{G}$ ($|\mathcal{P}_d|{=}150$); $\mathcal{U}_d=\mathcal{G}\setminus\mathcal{P}_d$
is unlabeled and may contain true positive genes $\mathcal{P}_d^\star\supseteq\mathcal{P}_d$. Each
gene has mechanism-only (see Section~\ref{subsec:data}) text $T_g$. Writing $\mathcal{T}$ for the
space of text strings, we seek
\begin{equation}
s_\theta:\ \mathcal{T}\times\mathcal{T}\ \to\ \mathbb{R},
\qquad
r_d = \dargsort_{g\in\mathcal{G}}\, s_\theta(T_d,T_g),
\label{eq:target}
\end{equation}
where $\dargsort$ orders genes by decreasing score, so the
highest-scoring gene is ranked first. Both arguments are text: the scorer sees a disease only
through $T_d$ and a gene only through $T_g$, which makes it applicable to a disease that
has no entry in any curated resource. The scorer is fit only on
$\{(T_d,\mathcal{P}_d)\}_{d\in\mathcal{D}_{\mathrm{tr}}}$, such that for
$d\in\mathcal{D}_{\mathrm{te}}$ the ranking $r_d$ places $\mathcal{P}_d^\star$ near the top from
$T_d$ alone: no seed genes, curated phenotype profile, or per-disease retraining. Treating $\mathcal{U}_d$
as unlabeled rather than negative requires one assumption, which ties the true prevalence of a
disease's genes to the positive-to-bag-size ratio $\rho$ used later to build training bags
(Sec.~\ref{sec:bagging}).

\begin{assumption}[Sparsity]
\label{ass:sparsity}
$|\mathcal{P}_d^\star|/N \ll \rho$ for every disease $d$.
\end{assumption}

A polygenic disease has at most a few hundred true genes out of $17{,}644$, well below the fraction
$\rho$ we place into a training bag. Such a bag is therefore enriched for $d$ without our assuming
that any particular unlabeled gene is negative. With $\rho{=}0.1$ the assumption fails only beyond
${\sim}1{,}760$ true genes per disease; our labelled sets give $|\mathcal{P}_d|/N=0.0085$, $12\times$
below $\rho$, and even each disease's top $1{,}000$ Open Targets associations ($0.057$) stay below it.

\subsection{Text embeddings}
\label{sec:embeddings}
A frozen sentence encoder $\phi(\cdot)$ mean-pools final token states
$\{\bm h_t\}$ under mask $\{m_t\}$ into a fixed-size vector:
\begin{equation}
\phi(T)=\Big(\textstyle\sum_{t} m_t\,\bm h_t\Big)\big/\big(\textstyle\sum_{t} m_t\big)\in\mathbb{R}^{D}.
\label{eq:meanpool}
\end{equation}
We precompute $\bm x_d=\phi(T_d)$ and $\bm e_g=\phi(T_g)$ once; $\phi$ is frozen, so training
touches only the attention projections and head. $T_g$ has disease names and references stripped;
$T_d$ contains no gene symbols. Here $D$ is the output dimension of $\phi$. A general-domain
encoder (\texttt{all-MiniLM-L6-v2}~\cite{minilm}) is deliberately used in place of a specialized biomedical encoder so
that encoder memorization of disease-gene links is an implausible explanation for the results;
\appref{section:encoder_experiments}{H} shows the result is not an artifact of this choice.

\subsection{Disease-conditioned cross-attention scorer}
\label{sec:attention}
For a bag $B=\{g_1,\dots,g_n\}$ with embeddings $\bm e_i$ and disease embedding $\bm x_d$:
\begin{equation}
\bm q = \bm W_q\bm x_d+\bm b_q,\quad
\bm k_i = \bm W_k\bm e_i,\quad
\bm v_i = \bm W_v\bm e_i,
\label{eq:qkv}
\end{equation}
with $\bm W_q,\bm W_k,\bm W_v$ learned projections and $\bm b_q$ a learned query bias. The disease
enters the scorer only here, through $\bm q$; the projections and $\bm b_q$ are shared across all
diseases. The bias is not rank-neutral: $\langle\bm b_q,\bm k_i\rangle$ adds a disease-independent
term to every gene's score, and with $\bm x_d$ zeroed the query reduces to $\bm b_q$ alone, a single
learned query shared by all diseases (the $-$conditioning ablation of Sec.~\ref{sec:ablations}). The disease-gene
compatibility and resulting attention weight are
\begin{equation}
s_\theta(T_d,T_{g_i}) = s_i = \frac{\langle \bm q,\bm k_i\rangle}{\sqrt{d_k}},
\qquad
a^{(B)}_i = \operatorname{softmax}_i(s_i),
\label{eq:attn}
\end{equation}
The logit $s_i$ is the scorer of Eq.~\eqref{eq:target}: it depends on the disease and the gene
alone, not on which bag $g_i$ was sampled into. The read-out weight $a^{(B)}_i$ normalizes it over
the bag $B$, so its \emph{magnitude} is bag-dependent while its \emph{order} is not
(Lemma~\ref{lem:rankinv}); ranking by either is therefore equivalent. The head also pools values
into a bag statistic,
\begin{equation}
\bm z=\sum_{i=1}^{n} a^{(B)}_i\,\bm v_i,
\qquad
\pi(B\mid d)=\sigma\!\big(\bm w^\top\psi(\bm z)+c\big)\in[0,1],
\label{eq:head}
\end{equation}
with $\psi$ a MLP, $\bm w$ and $c$ the head's weight and bias, and $\rho$ reserved
throughout for the positive sampling ratio of Sec.~\ref{sec:bagging}. This bag statistic $\pi$ is
what gets supervised during training; the per-gene weights $a^{(B)}_i$ are what get read out at
inference.

\subsection{Bagging and hard-negative mining}
\label{sec:bagging}
Because labels are at the bag level, we sample a fixed number of bag pairs of fixed size $b$ per
training disease. A dense bag mixes a few positives among unlabeled (background) genes,
\begin{equation}
B^{+}_d=\{g\!\sim\!\mathcal{P}_d\}_{k_{+}}\cup\{g\!\sim\!\mathcal{U}_d\}_{b-k_{+}},
\qquad k_{+}=\lceil \rho b\rceil,
\label{eq:densebag}
\end{equation}
and a sparse contrasting bag draws its ``hard negatives'' from \emph{other} diseases' positives
rather than from $\mathcal{U}_d$ alone, so the model has to learn disease specificity rather than
just recognizing generally well-studied genes:
\begin{equation}
B^{-}_d=\Big\{g\sim\!\!\bigcup_{d'\neq d}\!\mathcal{P}_{d'}\setminus\mathcal{P}_d\Big\}_{k_{+}}
\cup\{g\sim\mathcal{U}_d\}_{b-k_{+}} .
\label{eq:sparsebag}
\end{equation}
All draws within a bag are made without replacement, and every pool in
Eqs.~\eqref{eq:densebag}--\eqref{eq:sparsebag} other than $\mathcal{P}_d$ itself is disjoint from
$\mathcal{P}_d$. No unlabeled gene is ever given an individual negative label; only the bag-level
statistic is supervised.

\begin{proposition}[Bag degeneracy]
\label{prop:degeneracy}
If $|B|=1$, the read-out score is $a^{(B)}_1\equiv 1$ for every $\theta$, and
$\nabla_{\bm W_q,\bm W_k}\,\pi(B\mid d)=\bm 0$.
\end{proposition}

A bag of one gives attention nothing to weigh against: all the weight lands on that single gene
whatever the query and key vectors are. Bagging with $b\ge2$ is therefore what makes
$\bm W_q,\bm W_k$ trainable at all. Proofs in \appref{sec:proofs}{A}.

\begin{proposition}[Expected positive-rate gap]
\label{prop:gap}
For every training disease $d$: \textup{(i)} by construction,
$|B^{+}_d\cap\mathcal{P}_d|=k_{+}$ and $|B^{-}_d\cap\mathcal{P}_d|=0$ deterministically, since
$B^+_d$'s positive slots are drawn only from $\mathcal{P}_d$ while $B^-_d$'s hard-negative and
background slots are both drawn from sets disjoint from $\mathcal{P}_d$
(Eqs.~\ref{eq:densebag}--\ref{eq:sparsebag}). \textup{(ii)} Let
$\mathcal{H}_d=\bigcup_{d'\neq d}\mathcal{P}_{d'}\setminus\mathcal{P}_d$ be the hard-negative pool
and $q_d=|\mathcal{H}_d\cap\mathcal{P}_d^\star|/|\mathcal{H}_d|$ the fraction of it that is truly
associated with $d$ (pleiotropy). Then
\begin{equation}
\mathbb{E}\big[|B^{+}_d\cap\mathcal{P}_d^\star|\big]-\mathbb{E}\big[|B^{-}_d\cap\mathcal{P}_d^\star|\big]
\;=\; k_{+}\,(1-q_d) \;\ge\; 0,
\label{eq:gap}
\end{equation}
with equality only if every hard negative is a true gene of $d$. Under disease exclusivity
($q_d{=}0$) the gap is the full $k_+$.
\end{proposition}

A dense bag is stacked with genes already known to belong to $d$; a sparse bag is built from genes
known to belong to \emph{other} diseases. Most genes in either are unlabeled and may in truth be
positives, yet the dense bag is guaranteed to contain more $d$-relevant genes in expectation. That
margin enables the contrastive loss without ever trusting an unlabeled gene either way, and
Assumption~\ref{ass:sparsity} keeps it from being swamped by true positives hidden in the shared
background. Pleiotropy shrinks the gap but never reverses it. Estimating $\mathcal{P}_d^\star$ by
each disease's extended Open Targets association list, $q_d$ ranges from $0.06$ to $0.16$ (mean
$0.12$), so the gap stays at least $0.84\,k_+$; two diseases share on average only $9.4$ of their
$150$ labelled genes. Injecting pleiotropy up to $q_d{\approx}0.93$ lowers accuracy monotonically,
as Eq.~\eqref{eq:gap} predicts (\appref{sec:pleiotropy}{S}).

\subsection{Contrastive objective}
\label{sec:objective}
We minimize a margin-based contrastive loss over a shared disease query:
\begin{equation}
\mathcal{L}(\theta)=\mathbb{E}_{d}\,\mathbb{E}_{B^{+}_d,\,B^{-}_d}\Big[
\big[\pi(B^{-}_d\mid d)-\pi(B^{+}_d\mid d)+m\big]_{+}\Big],
\label{eq:contrastive}
\end{equation}
with margin $m>0$. This asks only for the relative statement that a bag containing $d$'s genes
is more relevant to $d$ than one that is not, which is all that weak PU labels can support. Note
that a bag-level BCE is not an admissible alternative here: it would require asserting that a
sparse bag is \emph{negative}, whereas its genes are merely unlabeled and may well be true
positives. The contrastive form lets us supervise at the bag level without ever making
that assertion. The comparison the PU setting does admit, against a per-gene BCE, is reported in
\appref{sec:supervision}{F}.

\subsection{Training and inference}
\label{sec:training}
Training samples $(B^{+}_d,B^{-}_d)$ pairs, computes both bag statistics under a shared query,
and minimizes Eq.~\eqref{eq:contrastive} by Adam~\citep{adam}; only $\{\bm W_q,\bm W_k,\bm W_v\}$
and the head $\{\psi,\bm w,c\}$ are updated, with softmax taken over the bag's genes. At inference the entire
universe is fed as a single bag ($n{=}N$):
\begin{equation}
\label{eq:inference}
a^{(\mathcal{G})}_i
= \operatorname{softmax}_i\!\Big(\tfrac{\langle \bm W_q\bm x_d+\bm b_q,\,\bm W_k\bm e_i\rangle}{\sqrt{d_k}}\Big),
\end{equation}
for $i=1,\dots,N$, with no labels, bags, or curated disease-gene knowledge involved. Training normalizes the
softmax over $b{=}50$ genes and inference over all $N{=}17{,}644$, but the normalizer is a positive
constant shared by every gene in a bag and cancels from every pairwise comparison:

\begin{lemma}[Rank invariance to bag size]
\label{lem:rankinv}
Fix a disease $d$ and let $B, B'$ be any two bags (of possibly different sizes) with
$g_i,g_j\in B\cap B'$. Then
\begin{equation}
\label{eq:rankinvariance}
\begin{split}
\dargsort_{g\in B} a^{(B)}(d,g)
&= \dargsort_{g\in B} s_\theta(T_d,T_g)\\
&= \dargsort_{g\in B} \langle \bm W_q\bm x_d+\bm b_q,\,\bm W_k\bm e_g\rangle,
\end{split}
\end{equation}
where $a^{(B)}(d,g)$ is the weight gene $g$ receives when scored within bag $B$. Moreover, for any
$g,g'\in B\cap B'$, $a^{(B)}(d,g)\ge a^{(B)}(d,g')$ if and only if $a^{(B')}(d,g)\ge a^{(B')}(d,g')$:
the magnitudes depend on the normalizer, the ordering does not.
\end{lemma}

The ordering the model learns on $50$-gene bags is therefore the ordering it produces over all
$17{,}644$, so inference computes Eq.~\eqref{eq:target} exactly rather than approximating it. A score is interpretable only relative to the genes it was normalized against, so the model delivers an ordering by likely relevance, not a calibrated probability of association. Scoring a disease costs $O(NDd_k)$, linear in universe size, and reduces to a single batched matrix multiplication.
Proof in \appref{sec:proofs}{A}, pseudocode in \appref{sec:algorithm}{B}.

\section{Experimental Setup}

\subsection{Data}
\label{subsec:data}

\paragraph{Gene descriptions ($T_g$).}
To construct the mechanism-only gene texts, we retrieve structured annotations from MyGene.info~\cite{mygene}, including the gene symbol, full name, biotype, curated pathway memberships (aggregated from KEGG, Reactome, WikiPathways, and PID), and Gene Ontology~\cite{ashburner2000gene} terms (spanning molecular function, biological process, and cellular component). We retain exclusively mechanism-level terms, filtering out any pathway or ontology term whose name references a disease or phenotype. Each candidate gene is then rendered into a text template: ``Gene $g$ $\langle$name$\rangle$ is a $\langle$biotype$\rangle$. It is involved in pathways including: $\langle$pathways$\rangle$. Molecular functions and processes: $\langle$processes$\rangle$''.

\paragraph{Disease descriptions ($T_d$).}
The clinical disease descriptions are sourced from the Open Targets Platform~\cite{opentargets} and rendered as: ``Clinical profile and physiological symptoms of $\langle$disease$\rangle$: $\langle$description$\rangle$''. This text specifies symptoms and phenotypes identically to a real user's query, but we rigorously verify that all gene symbols are excluded to prevent data leakage. The $47$ diseases span neurological and psychiatric, oncological, immune and inflammatory, cardio and metabolic, and other complex traits, and splits are random over the whole cohort.

\paragraph{Training labels.}
For gene labels, we use the Open Targets Platform~\cite{opentargets}. For each disease, we treat the top $150$ genes ranked by overall association evidence as the known positives $\mathcal{P}_d$, leaving all remaining genes in the universe as unlabeled. Fixing $|\mathcal{P}_d| = 150$ standardizes the positive count across all diseases; it was not tuned for performance, and the result is robust to this choice from $50$ to $300$ (\appref{sec:topk}{U}). Of these $150$, only a random $120$ are exposed to training for a training disease; the remaining $30$ are withheld and treated as unlabeled background, and serve as the evaluation targets in Setting~1 (Sec.~\ref{subsec:protocol}). The positive labels and the clinical descriptions are from different Open Targets data streams, ensuring no artefactual correlation between the inputs and the targets.

\subsection{Evaluation protocol}
\label{subsec:protocol}
\paragraph{Splits and repeated holdouts.}
We randomly hold out $17$ of the $47$ diseases from training, and independently withhold a random
$10\%$ of the gene universe from \emph{every} training bag; those gene embeddings are never an
input during training and are scored only at evaluation. The full train-and-evaluate cycle is
repeated over ten independent seeds, each drawing a fresh disease holdout and a fresh gene holdout,
and every result is reported as the mean over those runs with a $95\%$ Student-$t$ confidence
interval (half-width $t_{0.975,9}\,s/\sqrt{10}$, with $s$ the across-run standard deviation).
Hyperparameters were fixed on holdout seeds disjoint from these ten; the configuration and its
sensitivity are given in \appref{sec:hyperparams}{K}.

\paragraph{Evaluation grid.}
We evaluate on a $2\times2$ grid over a \emph{disease axis} (was the test disease trained on?) and
a \emph{gene axis} (was the test gene's embedding trained on?), giving four settings
(Fig.~\ref{fig:overview}b). In \textbf{Setting~1} the disease is seen, but only $120$ of its $150$
positives are exposed as labels; the remaining $30$ are disguised as unlabeled background and are
the sole evaluation targets, so ranking them highly still tests generalization.
\textbf{Setting~2}, our primary setting, withholds the disease entirely: all $150$ of its positives
appear only as unlabeled background during training. \textbf{Settings~3} and~\textbf{4} repeat
Settings~1 and~2 on the withheld genes, scoring only held-out positives whose embeddings the model
never saw.

\paragraph{Metrics.}
Our primary metric is \textbf{FE@1\%}, the fold-enrichment of true genes in the top $1\%$ of the
ranking (${\sim}176$ genes) over the count expected at random: an FE@1\% of $17$ means the shortlist
is $17\times$ as enriched as random selection. We take it as primary because it matches how a
prioritizer is actually used, producing a short candidate list for experimental validation,
and is comparable across diseases with different positive counts. \textbf{Recall@100} measures the
same actionable head as a yield. To score the whole ranking we report \textbf{NDCG}~\cite{ndcg} and
\textbf{AUPRC}~\cite{prauc}; in this positive-unlabeled setting AUPRC is a conservative
underestimate, since a highly ranked true-but-unlabeled gene is penalized as a false positive.
MRR, median rank, Recall@$\{10,50\}$ and AUROC are tabulated for every method in
\appref{sec:additional_metrics}{I}.

\begin{table*}[h]\centering
\setlength{\tabcolsep}{3.5pt}\small
\begin{tabular}{l rrrr @{\hspace{8pt}} rrrr}
\toprule
& \multicolumn{4}{c}{\textbf{Setting~1:} Seen disease, unseen labels} & \multicolumn{4}{c}{\textbf{Setting~2:} Unseen (zero-shot) disease} \\
\cmidrule(lr){2-5}\cmidrule(lr){6-9}
Method & FE@1\%$\uparrow$ & R@100$\uparrow$ & NDCG$\uparrow$ & AUPRC$\uparrow$ & FE@1\%$\uparrow$ & R@100$\uparrow$ & NDCG$\uparrow$ & AUPRC$\uparrow$ \\
\midrule
\multicolumn{9}{l}{\textit{Proposed model and ablations}} \\
\textbf{NovaRank (ours)} & \textbf{24.5$\pm$0.8} & \textbf{0.208$\pm$0.006} & \textbf{0.466$\pm$0.007} & \textbf{0.105$\pm$0.007} & \textbf{16.7$\pm$1.1} & \textbf{0.123$\pm$0.009} & \underline{0.574$\pm$0.011} & \textbf{0.098$\pm$0.009} \\
\quad $-$ hard negatives & \underline{23.2$\pm$1.1} & \underline{0.183$\pm$0.010} & \underline{0.393$\pm$0.007} & \underline{0.045$\pm$0.004} & \underline{16.6$\pm$1.2} & \underline{0.117$\pm$0.010} & 0.566$\pm$0.010 & 0.080$\pm$0.008 \\
\quad $-$ conditioning & 12.8$\pm$0.8 & 0.094$\pm$0.007 & 0.348$\pm$0.006 & 0.023$\pm$0.003 & 11.3$\pm$0.8 & 0.082$\pm$0.009 & 0.537$\pm$0.005 & 0.055$\pm$0.005 \\
\quad $-$ bi-encoder & 14.3$\pm$0.6 & 0.100$\pm$0.008 & 0.356$\pm$0.005 & 0.024$\pm$0.003 & 11.2$\pm$1.2 & 0.073$\pm$0.008 & 0.536$\pm$0.014 & 0.052$\pm$0.007 \\
\quad $-$ mean-pool & 9.9$\pm$1.1 & 0.066$\pm$0.016 & 0.327$\pm$0.011 & 0.021$\pm$0.006 & 7.0$\pm$1.3 & 0.047$\pm$0.014 & 0.498$\pm$0.014 & 0.042$\pm$0.009 \\
\multicolumn{9}{l}{\textit{Text-only retrieval (tier 1, ranked)}} \\
Cosine & 6.4$\pm$0.6 & 0.054$\pm$0.005 & 0.305$\pm$0.002 & 0.010$\pm$0.001 & 6.9$\pm$0.7 & 0.049$\pm$0.006 & 0.493$\pm$0.005 & 0.031$\pm$0.003 \\
TF-IDF & 3.0$\pm$0.2 & 0.017$\pm$0.002 & 0.277$\pm$0.002 & 0.004$\pm$0.000 & 3.1$\pm$0.4 & 0.020$\pm$0.003 & 0.452$\pm$0.004 & 0.014$\pm$0.001 \\
BM25 & 4.0$\pm$0.3 & 0.022$\pm$0.002 & 0.280$\pm$0.002 & 0.005$\pm$0.000 & 3.4$\pm$0.5 & 0.024$\pm$0.004 & 0.455$\pm$0.004 & 0.015$\pm$0.002 \\
\multicolumn{9}{l}{\textit{Popularity, disease-blind control (tier 1, ranked)}} \\
Popularity & 14.9$\pm$1.5 & 0.094$\pm$0.010 & 0.354$\pm$0.005 & 0.018$\pm$0.002 & 15.0$\pm$1.0 & 0.096$\pm$0.008 & 0.570$\pm$0.009 & 0.065$\pm$0.005 \\
\multicolumn{9}{l}{\textit{Needs a curated HPO profile (tier 2, ranked)}} \\
HPO overlap & 13.0$\pm$0.7 & 0.111$\pm$0.006 & 0.369$\pm$0.006 & 0.036$\pm$0.003 & 14.2$\pm$1.4 & 0.111$\pm$0.011 & \textbf{0.579$\pm$0.013} & \underline{0.093$\pm$0.009} \\
Network RWR & 10.7$\pm$0.7 & 0.087$\pm$0.006 & 0.355$\pm$0.005 & 0.031$\pm$0.002 & 12.2$\pm$1.1 & 0.094$\pm$0.009 & 0.560$\pm$0.010 & 0.076$\pm$0.007 \\
Phen2Gene & 11.1$\pm$0.9 & 0.089$\pm$0.008 & 0.358$\pm$0.008 & 0.033$\pm$0.004 & 12.2$\pm$1.0 & 0.096$\pm$0.009 & 0.559$\pm$0.011 & 0.075$\pm$0.008 \\
GADO & 5.6$\pm$0.5 & 0.037$\pm$0.005 & 0.305$\pm$0.004 & 0.010$\pm$0.001 & 5.1$\pm$0.7 & 0.033$\pm$0.006 & 0.487$\pm$0.008 & 0.027$\pm$0.003 \\
\multicolumn{9}{l}{\textit{Memorized knowledge, unverifiable zero-shot (tier 3, not ranked)}} \\
\textit{Phenolyzer}\textsuperscript{$\star$} & \textit{14.9$\pm$0.9} & \textit{0.120$\pm$0.007} & \textit{0.409$\pm$0.008} & \textit{0.058$\pm$0.005} & \textit{15.6$\pm$1.3} & \textit{0.123$\pm$0.009} & \textit{0.608$\pm$0.011} & \textit{0.116$\pm$0.009} \\
\textit{GPT-4o}\textsuperscript{$\star$} & \textit{15.8$\pm$0.6} & \textit{0.145$\pm$0.006} & \textit{0.424$\pm$0.007} & \textit{0.079$\pm$0.005} & \textit{13.4$\pm$0.7} & \textit{0.131$\pm$0.007} & \textit{0.589$\pm$0.005} & \textit{0.108$\pm$0.006} \\
\bottomrule
\end{tabular}
\caption{Settings~1 and~2. Mean$\pm$95\% CI over 10 repeated holdouts, each a different random $17$-disease split; all metrics higher-is-better ($\uparrow$). Bold${}={}$best, \underline{underline}${}={}$second among ranked methods. $\star$\,Phenolyzer and GPT-4o may already hold the held-out disease's genes in a curated database or in pretraining, so they are shown for reference and not ranked.
}
\label{tab:multirun_main}
\end{table*}

\subsection{Baselines} \label{sec:baselines}

We evaluate representatives of the families surveyed in Sec.~\ref{sec:related}, omitting prioritizers that require known disease genes or per-disease training~\cite{speos, kiml, mantis, toppgene, tranchevent2016candidate} since they cannot run on a new disease at all. No two prioritizers in this literature consume the same information about a target disease, so raw accuracy is not by itself a meaningful ranking. We therefore group comparators by what each is permitted to consult about the held-out target and rank only \emph{within} a group. The resulting three tiers order methods by reliance on curated knowledge, which inversely tracks our confidence in their zero-shot validity (input mappings in \appref{sec:baseline_inputs}{G}). Access is assessed per setting, so a method's tier changes when a setting withholds more (Settings~3 and~4).
\textbf{Tier 1} consults no curated per-gene or per-disease database and mirrors our model's inputs: TF-IDF~\cite{tfidf}, BM25~\cite{bm25}, and cosine similarity between gene and disease embeddings, plus a popularity prior estimated on the training diseases. Because our positives are each disease's top genes by association evidence, this prior approximates a marginal of the label-generating process: it estimates how often a gene is labelled positive for \emph{any} disease. It therefore bounds what study bias alone can deliver.
\textbf{Tier 2} needs no seed genes but does require a manually curated HPO profile for the target disease: HPO phenotype overlap~\cite{hpo}, an HPO-seeded network random walk~\cite{kohler2008walking}, Phen2Gene~\cite{phen2gene}, and GADO~\cite{gado}. These are verifiable zero-shot competitors, with the caveat that HPO annotations reflect historical study bias.
\textbf{Tier 3} cannot be certified zero-shot because it has uncontrollable access to established associations: Phenolyzer~\cite{phenolyzer}, which maps the disease name against curated databases, and GPT-4o~\cite{gpt4o}, prompted at temperature $0$ to rank genes from the clinical description. We cannot hold our test diseases out of their corpora, so we report this tier as a memorized-knowledge reference rather than ranking it.

\subsection{Ablation Studies} \label{sec:ablations}

Each ablation alters one component while holding the training data, bagging, and objective fixed (Table~\ref{tab:multirun_main}; \appref{sec:additional}{E}). Three of them cross the two mechanisms the model relies on. \textbf{No disease conditioning} zeroes the disease embedding, so the query reduces to the shared bias $\bm b_q$: one learned query for every disease, which is exactly attention-based MIL~\cite{milattention}; zero-shot FE@1\% falls from $16.7\times$ to $11.3\times$. The \textbf{bi-encoder} keeps our bag objective and bilinear scorer but removes the within-bag softmax coupling, training each gene with an independent dot-product objective. By Lemma~\ref{lem:rankinv} the bi-encoder and the full model share an inference-time function class and differ only in training, so their gap ($16.7\times$ vs.\ $11.2\times$ zero-shot FE@1\%) isolates the bag mechanism itself. \textbf{Mean-pooling} removes both. \textbf{No hard-negative mining} instead draws all sparse-bag genes from background rather than from other diseases' positives. Every ablation underperforms the full model across all four metrics and both disease settings. The three architectural ablations separate from it by wide margins; hard-negative mining is the subtler of the four, costing little at the head of the ranking but separating clearly on zero-shot AUPRC ($0.098$ vs.\ $0.080$) and on cross-disease specificity (Fig.~\ref{fig:specificity}). With the scorer held fixed, replacing the bag-contrastive objective with per-gene PU cross-entropy changes accuracy only slightly, and in either direction (\appref{sec:supervision}{F}). But the cross-attention scorer has no per-gene variant at all, since attention is defined over a set. Bagging is therefore an architectural requirement.

\section{Results \& Discussion}
\label{sec:results}

\paragraph{Seen and unseen diseases (Settings 1 and 2).}
Setting 1 evaluates prioritization for well-studied diseases with known disease-associated genes, whereas Setting 2 tests strict zero-shot generalization to new diseases. On our primary metric, top-1\% fold-enrichment (FE@1\%), our model attains the highest point estimate of any method in both settings, including tier 3. In the zero-shot setting (Setting 2) it reaches $16.7\times$ enrichment, above Phenolyzer ($15.6\times$), HPO overlap ($14.2\times$) and GPT-4o ($13.4\times$); the popularity prior ($15.0\times$) sits within our interval and is addressed below. On seen diseases (Setting 1) the enrichment rises to $24.5\times$. Among verifiable methods (Tiers 1 and 2) it leads R@100 and AUPRC in the zero-shot setting and places a close second on NDCG, where curated HPO overlap marginally exceeds it ($0.579$ vs.\ $0.574$, overlapping intervals). On Setting 1 it ranks first across all four metrics. The two Tier-3 tools attain slightly higher zero-shot AUPRC (Phenolyzer $0.116$, GPT-4o $0.108$ vs.\ ours $0.098$), but they consult resources we deliberately forgo, cannot be certified zero-shot, and are surpassed on both the primary FE@1\% metric and on seen diseases.

\paragraph{Separation from the popularity prior.}
The popularity prior ignores the disease entirely and ranks genes by how often they appear as positives across training diseases. It is strong here because it is fitted to our label source: Open Targets evidence favours well-studied genes, so the same genes top many diseases' lists. At $15.0\times$ FE@1\% its mean sits inside our $16.7\!\pm\!1.1$ interval, but compared holdout by holdout ours is higher in $9/10$ (paired Wilcoxon $p{=}0.002$). On Recall@100, a stricter shortlist than FE@1\% ($100$ genes rather than $176$), ours is higher in all $10$ ($p{=}0.001$), with a disease-level margin of $+0.023$ ($95\%$ cluster-bootstrap interval $[0.002,\,0.044]$). It also leads on every other head-of-list metric (R@10, R@50, MRR; \appref{sec:additional_metrics}{I}). The separation is decisive on the whole-list ranking. Zero-shot AUPRC is $0.098\!\pm\!0.009$ against $0.065\!\pm\!0.005$, and on seen diseases $0.105\!\pm\!0.007$ against $0.018\!\pm\!0.002$; the intervals do not overlap in either setting, ours is higher in all $10$ paired holdouts ($p{=}0.001$), and the disease-level margin is $+0.027$ $[0.008,\,0.048]$ (\appref{sec:statistics}{C}). This disease-blind prior emits one ranking for every disease by construction, whereas ours emits distinct rankings that recover disease-appropriate biology (shown below; \appref{sec:biovalidation}{J}), and it stays $2.8$--$7.7\times$ enriched among equally unstudied genes, where the prior is at chance (\appref{sec:popcontrol}{L}). A gene linked to no training disease scores zero under the prior however well its mechanism is known; ours ranks it from text (Settings~3 and~4).

\begin{figure}[h]
\centering
\includegraphics[width=0.8\columnwidth]{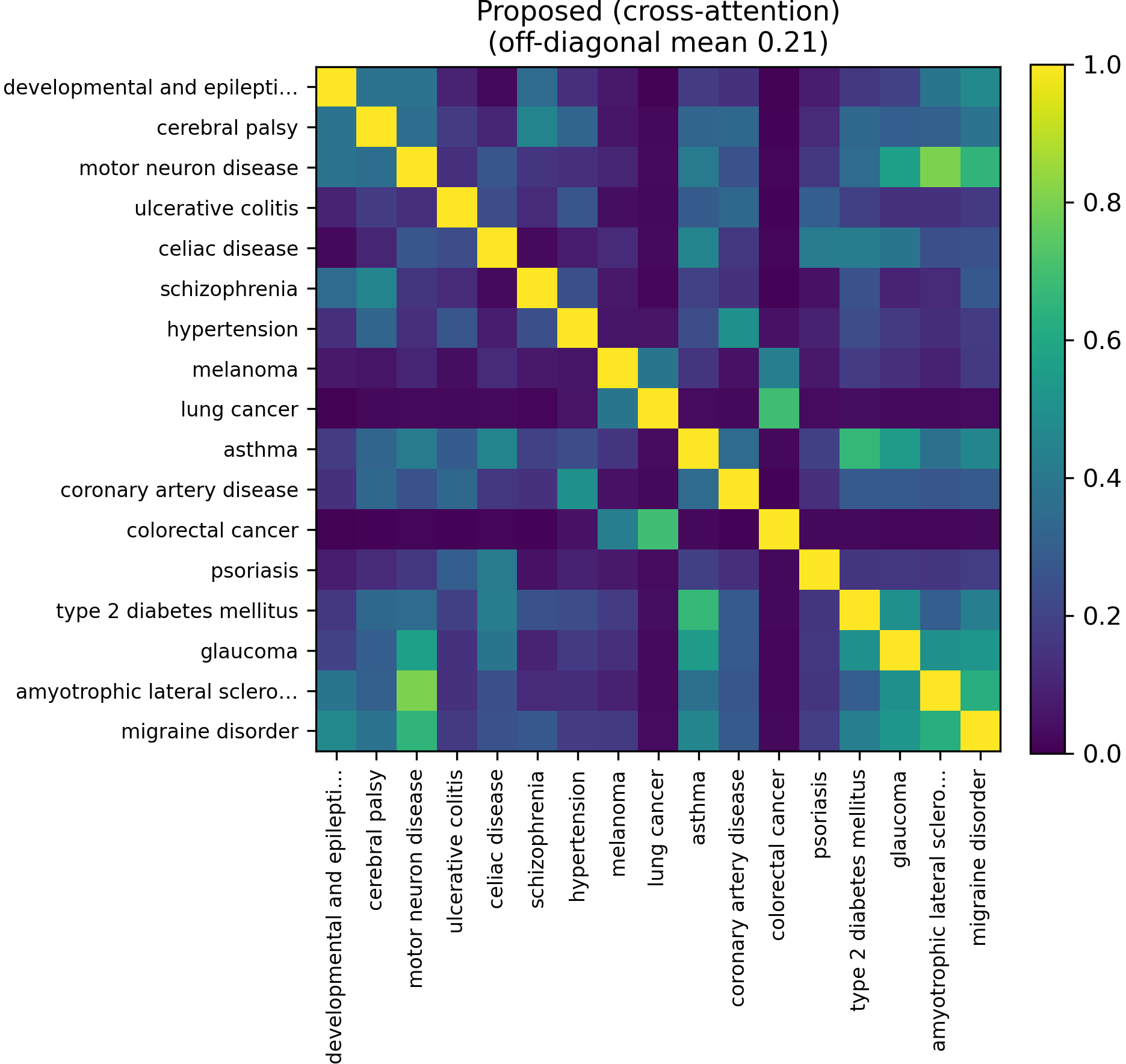}
\caption{Pairwise top-$100$ Jaccard overlap between the ranked gene lists the proposed model
produces for each pair of the $17$ holdout diseases.}
\label{fig:specificity}
\end{figure}

\paragraph{The rankings are disease-specific.}
Two controls, both independent of the accuracy intervals, show the model reads the disease text
rather than emitting one global gene prior. Shuffling the disease-text assignment lowers
zero-shot AUPRC from $0.098$ to $0.075$ (one-sided empirical $p<0.001$ over $1000$ derangements).
And across the $17$ holdout diseases the model's top-$100$ lists overlap at a
mean Jaccard of only $0.21$; ablating hard-negative mining raises this to $0.33$.
Fig.~\ref{fig:specificity} shows overlap low off-diagonal but high between related diseases such as cancers.

\begin{figure}[h]
\centering
\includegraphics[width=\columnwidth]{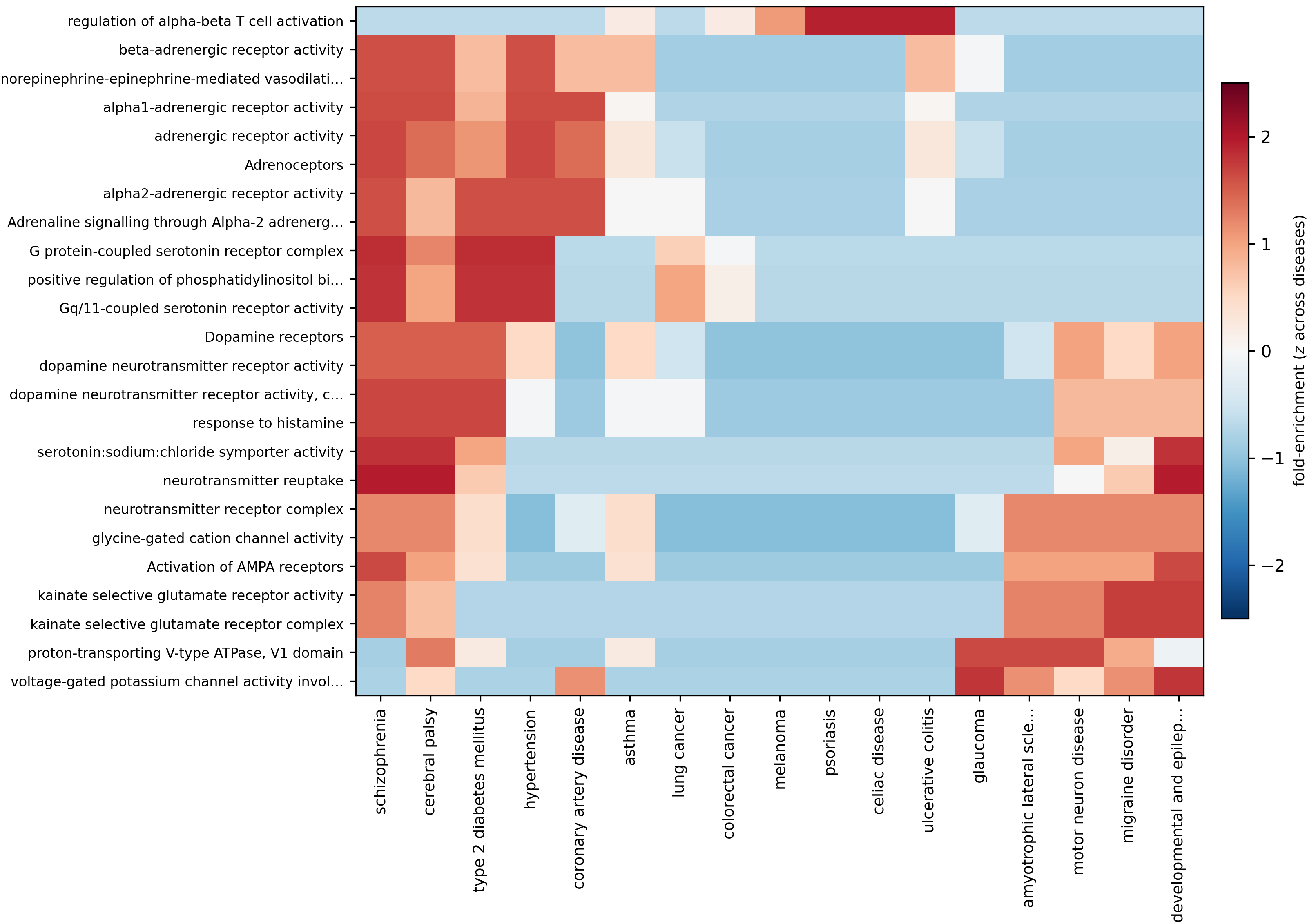}
\caption{Enrichment of the top-$1\%$ predicted genes across the $17$ holdout diseases. Rows are
the most differentially enriched GO terms and pathways; colour is fold-enrichment standardized
across diseases.}
\label{fig:enrichment}
\end{figure}

\paragraph{The rankings recover disease-appropriate biology.}
For each held-out disease, top-$1\%$ gene shortlist for over-representation of Gene Ontology (GO) terms and pathways against all the genes (hypergeometric test) the recovered terms match the disease. Clustering each disease's GO enrichment profile groups the holdout diseases into coherent classes, with the selected terms enriched $3.4\times$ more in their own class than in others (Fig.~\ref{fig:enrichment}). Every disease is ranked over the same gene annotations, so enrichment that differs by disease reflects the disease conditioning rather than the annotations themselves.

\paragraph{Generalization to unseen genes (Settings 3 and 4).}
Settings 3 and 4 withhold a random $10\%$ of genes from every training bag (full results in
\appref{sec:additional}{E}). This gene holdout does not restrict every method equally. For our model,
the held-out genes' embeddings are never an input during training. The popularity prior, in
contrast, still scores each held-out gene by its frequency as a positive across training diseases,
and the reference-tier methods likewise retain their annotations for these genes. As a result, the popularity prior scores higher on top-$1\%$ enrichment in both settings
($25.0\times$ and $16.6\times$ against our $20.6\times$ and $15.7\times$), while our model leads on
AUPRC by $3.0\times$ and $3.4\times$. Among fairly comparable methods, our model produces the most
enriched shortlists in both settings, indicating that the disease-conditioned attention transfers to
gene representations it never trained on rather than memorizing gene identities.

\paragraph{Robustness of the zero-shot result.}
Five further analyses, each on the ten reported holdouts unless stated, support the reading above.
\emph{Names removed:} retraining with gene symbols stripped from the gene text and disease names
stripped from the disease text leaves FE@1\% unchanged ($16.6\times$ vs.\ $16.6\times$ for the matched
control) and keeps $96\%$ of AUPRC, still above the popularity prior (\appref{sec:namestrip}{R}).
\emph{Disease families held out:} holding out each disease together with its whole Open Targets
disease family keeps $89\%$ of FE@1\% ($14.9\times$; cosine $7.1\times$), and AUPRC stays significantly
above the popularity prior on the same splits (\appref{sec:familyholdout}{T}).
\emph{Label depth:} from $50$ to $300$ labelled positives per disease, FE@1\% stays at or above
$14.4\times$ and the model beats cosine similarity on at least $37$ of $47$ diseases at every depth
(\appref{sec:topk}{U}).
\emph{Pleiotropy:} injecting true positives into the hard negatives lowers accuracy monotonically,
as Proposition~\ref{prop:gap} predicts (\appref{sec:pleiotropy}{S}).
\emph{Gene-level attention:} on held-out diseases, labelled positives receive $2.5\times$ the median
unlabelled gene's attention, and $1.5\times$ more under their own disease's query than under other
diseases' queries; for held-out developmental and epileptic encephalopathy, $19$ of the top $20$ genes
are known disease genes (\appref{sec:attnanalysis}{W}).

\section{Conclusion}
We introduced NovaRank, a disease-conditioned cross-attention model that prioritizes genes for
diseases it has never seen, from a free-text clinical description alone. The novel ``bag-of-genes''
formulation is what makes this architecture trainable, and we ground it both theoretically and
empirically. Across four evaluation settings NovaRank leads every method whose zero-shot status can
be verified on whole-list ranking, and matches the best of them at the head of the list. The stronger prioritizers reach their accuracy by consulting curated knowledge bases or by memorizing known disease-gene associations, which is what makes their zero-shot performance impossible to verify. Our rankings are disease-specific: the top-ranked genes carry biology appropriate to each disease. Ablating disease conditioning,
cross-attention, or hard-negative mining degrades performance in every setting, supporting each
design choice, and the result holds with gene and disease names removed, with whole disease families
held out, and across label depths.

\paragraph{Limitations and future work.}
Our results come from a corpus of $47$ diseases, which bounds both accuracy and statistical power
(\appref{sec:limitations}{D}). The $47$ diseases span the main therapeutic areas, and holding out whole disease families keeps $89\%$ of the zero-shot enrichment. The current method is not tied to that set, and we expect the model to learn better when the corpus is extended. Currently, attributes of genes are provided using textual descriptions, whereas expression atlases, loss-of-function intolerance scores, Copy Number Variants and GWAS statistics carry mechanism information that  the current description does not possess. Extending the scorer to accept these alongside text is our immediate future step.
We also score genes independently, ignoring the interactions captured by protein-interaction networks,
regulatory networks and knowledge graphs. Finally, we withheld curated disease-gene knowledge in order to make
the zero-shot claim verifiable. In deployment, however, a system should use all available knowledge, pairing the text scorer with curated evidence wherever it exists.

\section*{Acknowledgments}
CJG acknowledges the Melbourne Research Scholarship. This work was supported by the Australian
Research Council (ARC DP210101135) and a National Health and Medical Research Council Synergy Grant
(NHMRC GA202712).

\bibliography{aaai2027}

\ifsupplement
\appendix

\clearpage

\section*{Appendix}

\section{Proofs}
\label{sec:proofs}

\begin{proof}[\textbf{Proof of Proposition}~\ref{prop:degeneracy}]
For $B=\{g_1\}$, $a^{(B)}_1=\operatorname{softmax}_{i\in\{1\}}(s_1)=\exp(s_1)/\exp(s_1)=1$,
independent of $s_1$ and hence of $\bm W_q,\bm W_k$. Then $\bm z=a^{(B)}_1\bm v_1=\bm v_1$, so
$\pi(B\mid d)=\sigma(\bm w^\top\psi(\bm v_1)+c)$ depends on $\theta$ only through $\bm W_v$ and
the head; its gradient with respect to $\bm W_q,\bm W_k$ is identically zero.
\end{proof}

\begin{proof}[\textbf{Proof of Proposition}~\ref{prop:gap}]
(i) is immediate from Eqs.~\eqref{eq:densebag}--\eqref{eq:sparsebag}: $B^+_d$'s $k_+$ positive
slots are sampled from $\mathcal{P}_d$ by definition, and $B^-_d$'s $k_+$ hard-negative slots are
sampled from $\bigcup_{d'\neq d}\mathcal{P}_{d'}\setminus\mathcal{P}_d$, which excludes
$\mathcal{P}_d$ by construction; the remaining $b-k_+$ slots of both bags are drawn from the same
background pool $\mathcal{U}_d=\mathcal{G}\setminus\mathcal{P}_d$, also disjoint from
$\mathcal{P}_d$.

For (ii), since $\mathcal{P}_d\subseteq\mathcal{P}_d^\star$, each of the $k_+$ positive draws in
$B^+_d$ is a true positive with certainty, contributing exactly $k_+$ to
$\mathbb{E}[|B^+_d\cap\mathcal{P}_d^\star|]$. The background slots in $B^+_d$ and $B^-_d$ are
drawn from the identical distribution over $\mathcal{U}_d$ and so contribute equal expected true
positives to both sides, cancelling in the difference. The $k_+$ hard-negative slots of $B^-_d$
are drawn without replacement from $\mathcal{H}_d$; each slot is nonetheless marginally uniform
over $\mathcal{H}_d$, so by linearity of expectation they contribute $k_+\,q_d$ true positives.
The difference is therefore $k_+-k_+q_d=k_+(1-q_d)\ge0$, with equality only when $q_d{=}1$.
Assumption~\ref{ass:sparsity} does not enter the expectation; it keeps the common background
contribution, and hence the variance it adds to both bags, small relative to this gap.
\end{proof}

Pleiotropic genes, with true links to more than one disease, enter only through $q_d$: they can add
true positives to $B^-_d$'s hard-negative slots but never remove the $k_+$ certain ones from
$B^+_d$, so the gap can shrink but cannot change sign, and it vanishes only at $q_d{=}1$.

\begin{proof}[\textbf{Proof of Lemma}~\ref{lem:rankinv}]
Write $s_i=\langle \bm q,\bm k_i\rangle/\sqrt{d_k}$ for the logit of gene $g_i$ under query
$\bm q=\bm W_q\bm x_d+\bm b_q$; this depends only on $d$ and $g_i$, not on which bag $g_i$ was
sampled into. For any bag $B$, $a^{(B)}_i=\exp(s_i)/Z_B$ with $Z_B=\sum_{j\in B}\exp(s_j)>0$ a common
constant across $i\in B$, so $a^{(B)}_i\ge a^{(B)}_j \iff \exp(s_i)\ge\exp(s_j)\iff s_i\ge s_j$,
since $\exp(\cdot)$ is strictly increasing and $Z_B$ cancels. So $\dargsort$ over $a^{(B)}_i$ and
over $s_i$ agree on $B$; the second equality in Eq.~\eqref{eq:rankinvariance} then follows since
$s_i=\langle \bm W_q\bm x_d+\bm b_q,\bm W_k\bm e_i\rangle/\sqrt{d_k}$ is that inner product times
the positive constant $1/\sqrt{d_k}$. Now take $g_i,g_j\in B\cap B'$ with $B\neq B'$: the
logits $s_i,s_j$ are the same real numbers in either bag, so
$a^{(B)}_i\ge a^{(B)}_j \iff s_i\ge s_j \iff a^{(B')}_i\ge a^{(B')}_j$, even though $Z_B\neq
Z_{B'}$ and the absolute values $a_i^{(B)}\neq a_i^{(B')}$ may differ. The pairwise order does not
depend on $|B|$. \qedhere
\end{proof}

\section{Full Algorithm}
\label{sec:algorithm}
\begin{algorithm}[H]
\caption{Disease-conditioned cross-attention MIL}
\label{alg:method}
\begin{algorithmic}[1]
\REQUIRE universe $\mathcal{G}$; positives $\{\mathcal{P}_d\}$, unlabeled $\mathcal{U}_d=\mathcal{G}\setminus\mathcal{P}_d$; frozen encoder $\phi$; texts $\{T_d\},\{T_g\}$
\REQUIRE $M$ bags/disease, bag size $b$, ratio $\rho$, margin $m$
\STATE $\bm x_d\!\gets\!\phi(T_d)$, $\ \bm e_g\!\gets\!\phi(T_g)$ \COMMENT{precompute; $\phi$ frozen}
\STATE init $\theta{=}\{\bm W_q,\bm b_q,\bm W_k,\bm W_v,\psi,\bm w,c\}$;\ $k_{+}\!\gets\!\lceil\rho b\rceil$
\STATE \textbf{def} \textsc{Attend}$(d,B)$: $\bm q{=}\bm W_q\bm x_d{+}\bm b_q$;\ $s_i{=}\langle\bm q,\bm W_k\bm e_i\rangle/\sqrt{d_k}$;\ \textbf{return} $a_i{=}\mathrm{softmax}_i(s_i)$
\STATE \textbf{def} \textsc{BagStat}$(d,B)$: $a{=}\textsc{Attend}(d,B)$;\ $\bm z{=}\sum_i a_i\bm W_v\bm e_i$;\ \textbf{return} $\sigma(\bm w^{\!\top}\!\psi(\bm z){+}c)$
\STATE \textbf{Training}
\REPEAT
  \STATE $\ell\gets 0$
  \FOR{disease $d$ in a minibatch, $\times M$ bag pairs}
    \STATE $B^{+}\!\gets\!k_{+}$ pos.\ $\sim\!\mathcal{P}_d$, $\ b{-}k_{+}$ bkg.\ $\sim\!\mathcal{U}_d$ \COMMENT{dense}
    \STATE $B^{-}\!\gets\!k_{+}$ hard neg.\ $\sim\!\bigcup_{d'\neq d}\!\mathcal{P}_{d'}\!\setminus\!\mathcal{P}_d$, $\ b{-}k_{+}$ bkg.\ $\sim\!\mathcal{U}_d$ \COMMENT{HNM}
    \STATE $\pi^{+}\!\gets\!\textsc{BagStat}(d,B^{+})$,\ $\pi^{-}\!\gets\!\textsc{BagStat}(d,B^{-})$
    \STATE $\ell\gets\ell+[\,\pi^{-}-\pi^{+}+m\,]_{+}$ \COMMENT{Eq.~\eqref{eq:contrastive}}
  \ENDFOR
  \STATE $\theta\gets\textsc{Adam}(\theta,\nabla_\theta\ell)$ \COMMENT{projections + head; $\phi$ frozen}
\UNTIL{converged}
\STATE \textbf{Inference} (rank all genes for query disease $d$)
\STATE $\{a_i\}_{i=1}^{N}\gets\textsc{Attend}(d,\mathcal{G})$ \COMMENT{whole universe as one bag}
\STATE \textbf{return} ranking $\dargsort_i a_i$ \COMMENT{Eq.~\eqref{eq:inference}}
\end{algorithmic}
\end{algorithm}

\section{Statistical Protocol}
\label{sec:statistics}
All tabulated values are mean $\pm$ a $95\%$ Student-$t$ confidence interval over the $K{=}10$
repeated holdouts, with half-width $t_{0.975,K-1}\,s/\sqrt{K}$ and $s$ the across-run standard
deviation. Because those holdouts draw their diseases from a common pool of $47$ and
overlap across runs, they are \emph{correlated}, and these intervals should be read as indicative
rather than as an exact test. We therefore add two paired analyses. \emph{Per holdout}, every
method is scored on the same ten splits, and a one-sided paired Wilcoxon signed-rank test over the
ten split-level means asks how consistently the model is ahead. \emph{Per disease}, a cluster
bootstrap resamples the held-out diseases as the independent unit rather than the correlated runs
($10^4$ resamples), after aggregating to one value per unique held-out disease (all $47$ diseases
appear in at least one run's holdout). Table~\ref{tab:paired} reports both against the popularity
prior in Setting~2. The model is also ahead of every ranked baseline on FE@1\% in at least $9$ of
$10$ holdouts. Against the popularity prior the disease-level margin is $+0.023$ $[0.002,\,0.044]$
on Recall@100 and $+0.027$ $[0.008,\,0.048]$ on AUPRC, both excluding zero; on FE@1\% it is
$+1.1\times$ $[-1.2,\,3.5]$, positive but not separated at the disease level, so our head-of-list
claim against the prior rests on the per-holdout test and on Recall@100.

\begin{table}[h]\centering
\setlength{\tabcolsep}{3pt}\small
\begin{tabular}{l cc}
\toprule
Metric & Holdouts ahead ($p$) & Disease-level margin [95\% CI] \\
\midrule
FE@1\% & 9/10 (0.002) & $+1.1$ $[-1.2,\,3.5]$ \\
R@100 & 10/10 (0.001) & $+0.023$ $[0.002,\,0.044]$ \\
AUPRC & 10/10 (0.001) & $+0.027$ $[0.008,\,0.048]$ \\
\bottomrule
\end{tabular}
\caption{Paired Setting-2 comparison against the popularity prior. Holdouts in which NovaRank
scores higher, with the one-sided Wilcoxon $p$ over the ten holdouts, and the disease-level
cluster-bootstrap margin. All three per-holdout tests remain at $p\le0.04$ after Holm correction
over the full family of baselines and metrics.}
\label{tab:paired}
\end{table}
We also use two further controls: a text-shuffle permutation
test ($1000$ derangements of the disease-text assignment, one-sided empirical $p$) and
hypergeometric over-representation with Benjamini--Hochberg correction~\cite{benjamini1995controlling}
for the enrichment analysis (background $=$ the $17{,}644$-gene universe).

\textbf{Model selection and evaluation use disjoint seeds.} Training hyperparameters were fixed by
a grid search on one set of repeated holdouts, and all reported results are computed on ten
further random splits never used for selection; the estimates are therefore unbiased with respect
to hyperparameter selection, though they remain conditioned on a single $47$-disease corpus. At
the tuned configuration the general-domain MiniLM and the biomedical PubMedBERT encoders were
within noise of one another (grid zero-shot AUPRC $0.113$ vs.\ $0.110$); we adopt MiniLM for the
leakage argument of Sec.~\ref{sec:embeddings} rather than on accuracy grounds. Curated baselines
(HPO overlap, HPO-seeded network RWR, Phen2Gene, GADO, Phenolyzer) are run with their published
tools at default parameters, given each disease's HPO-term profile or name; the GPT-4o protocol is
given in full in \appref{sec:llmprotocol}{N}.

\section{Extended Limitations}
\label{sec:limitations}
\paragraph{Statistical power.} The disease set is limited ($47$ diseases; $30$ training, $17$ held
out). The repeated holdouts draw from one corpus and overlap across runs. The $47$ diseases span the
main therapeutic areas; extending the hierarchical Open Targets list mostly adds sub-types of
these diseases rather than new areas.

\paragraph{Heterogeneous per-disease advantage.} The small average margin over the popularity prior
masks a strongly bimodal per-disease pattern. The zero-shot advantage is large and positive for
text-informative, highly polygenic diseases (major depressive disorder, developmental and epileptic
encephalopathy, type~2 diabetes) and small-to-negative for a few popularity-dominated cohorts; the
model exceeds the popularity prior on $27/47$ held-out diseases.

\paragraph{Tier 3 Baselines} Phenolyzer and GPT-4o post higher whole-list
AUPRC on unseen diseases (Setting~2: $0.116$ and $0.108$ vs.\ our $0.098$), and curated HPO overlap
narrowly leads on NDCG ($0.579$ vs.\ $0.574$). These tools consult resources that a new disease
does not have, and all of them are surpassed on our primary FE@1\% metric.

\paragraph{Label provenance and residual leakage.} Our positives are Open Targets association
scores and not guaranteed to be independently validated causal genes. So the label set inherits that resource's
study bias. Separately, the corpus contains a few closely related diseases: developmental and epileptic
encephalopathy is an ontology descendant of epilepsy, amyotrophic lateral sclerosis of motor neuron
disease, and Crohn's disease and ulcerative colitis are siblings under inflammatory bowel disease.
These are potential leakage paths in runs that hold one member out while training on the other, and
they also strain the disease-exclusivity idealization in Proposition~\ref{prop:gap}(ii), since one
member's positives may be sampled as hard negatives for the other. As Proposition~\ref{prop:gap}
notes, this can only shrink the dense-versus-sparse margin, never reverse it. The family holdout of
\appref{sec:familyholdout}{T} removes these paths entirely, holding each disease out together with
its whole Open Targets family, and keeps $89\%$ of the zero-shot FE@1\%.

\section{Additional Experiments on Performance on Genes unexposed to the model (Setting 3 and 4)}
\label{sec:additional}
\paragraph{Generalization to unseen genes (Settings~3--4).} To confirm the model ranks genes by their text
and learned disease compatibility rather than by memorized identity, we additionally withhold a random
$10\%$ of the gene universe from every training bag (Table~\ref{tab:multirun_unseen_genes}); those
embeddings never enter training, and we score the held-out positives that fall in the withheld set. Among
the methods held to the same no-curation constraints, the proposed model is the strongest on both settings:
on Setting~3 (seen disease, unseen gene) its top $1\%$ is $20.6\times$ enriched (AUPRC $0.087$), and on the hardest Setting~4 (unseen disease \emph{and} unseen gene) it again leads that group on both
FE@1\% ($15.7\times$) and AUPRC ($0.044$). Absolute numbers are naturally lower when the disease
and the gene are both new, and the knowledge tools that have already seen the withheld gene rank higher
there; that the cross-attention still tops every information-restricted method on both settings is consistent with generalisation across both dimensions of the zero-shot problem. In these settings the popularity
prior and the curated and memorized tiers retain the withheld gene's annotations the model was denied,
and are shown as reference.

\begin{table*}[h]\centering
\setlength{\tabcolsep}{3.5pt}\small
\begin{tabular}{l rrrr @{\hspace{8pt}} rrrr}
\toprule
& \multicolumn{4}{c}{\textbf{Setting~3:} Seen disease $\times$ unseen gene} & \multicolumn{4}{c}{\textbf{Setting~4:} Unseen disease $\times$ unseen gene} \\
\cmidrule(lr){2-5}\cmidrule(lr){6-9}
Method & FE@1\%$\uparrow$ & R@100$\uparrow$ & NDCG$\uparrow$ & AUPRC$\uparrow$ & FE@1\%$\uparrow$ & R@100$\uparrow$ & NDCG$\uparrow$ & AUPRC$\uparrow$ \\
\midrule
\multicolumn{9}{l}{\textit{Proposed model and ablations}} \\
\textbf{NovaRank (ours)} & \textbf{20.6$\pm$3.5} & \textbf{0.185$\pm$0.034} & \textbf{0.379$\pm$0.032} & \textbf{0.087$\pm$0.022} & \textbf{15.7$\pm$2.5} & \textbf{0.126$\pm$0.022} & \textbf{0.307$\pm$0.021} & \textbf{0.044$\pm$0.015} \\
\quad $-$ hard negatives & \underline{20.2$\pm$3.6} & \underline{0.157$\pm$0.029} & \underline{0.298$\pm$0.019} & \underline{0.027$\pm$0.008} & \underline{14.7$\pm$2.3} & \underline{0.111$\pm$0.019} & \underline{0.278$\pm$0.010} & \underline{0.020$\pm$0.006} \\
\quad $-$ conditioning & 12.4$\pm$2.8 & 0.093$\pm$0.021 & 0.269$\pm$0.016 & 0.017$\pm$0.008 & 10.5$\pm$1.7 & 0.079$\pm$0.016 & 0.260$\pm$0.008 & 0.013$\pm$0.006 \\
\quad $-$ bi-encoder & 14.7$\pm$2.7 & 0.098$\pm$0.025 & 0.275$\pm$0.014 & 0.017$\pm$0.005 & 10.8$\pm$2.0 & 0.071$\pm$0.017 & 0.263$\pm$0.013 & 0.012$\pm$0.005 \\
\quad $-$ mean-pool & 10.1$\pm$1.9 & 0.081$\pm$0.018 & 0.253$\pm$0.014 & 0.013$\pm$0.006 & 8.4$\pm$1.9 & 0.061$\pm$0.020 & 0.250$\pm$0.013 & 0.012$\pm$0.006 \\
\multicolumn{9}{l}{\textit{Text-only retrieval (tier 1, ranked)}} \\
Cosine & 7.4$\pm$1.0 & 0.055$\pm$0.008 & 0.239$\pm$0.008 & 0.008$\pm$0.001 & 7.3$\pm$1.5 & 0.055$\pm$0.014 & 0.242$\pm$0.009 & 0.008$\pm$0.002 \\
TF-IDF & 4.0$\pm$0.7 & 0.028$\pm$0.006 & 0.218$\pm$0.006 & 0.003$\pm$0.001 & 3.6$\pm$0.6 & 0.024$\pm$0.005 & 0.219$\pm$0.007 & 0.003$\pm$0.002 \\
BM25 & 4.4$\pm$0.7 & 0.030$\pm$0.006 & 0.219$\pm$0.007 & 0.004$\pm$0.001 & 3.9$\pm$0.5 & 0.025$\pm$0.005 & 0.221$\pm$0.008 & 0.004$\pm$0.002 \\
\midrule
\multicolumn{9}{l}{\textit{Retains the withheld gene's annotations (not ranked)}} \\
\textit{Popularity} & \textit{25.0$\pm$3.9} & \textit{0.169$\pm$0.034} & \textit{0.335$\pm$0.024} & \textit{0.029$\pm$0.009} & \textit{16.6$\pm$2.0} & \textit{0.112$\pm$0.017} & \textit{0.283$\pm$0.011} & \textit{0.013$\pm$0.003} \\
\textit{HPO overlap} & \textit{16.2$\pm$1.8} & \textit{0.133$\pm$0.016} & \textit{0.307$\pm$0.013} & \textit{0.039$\pm$0.008} & \textit{15.9$\pm$2.6} & \textit{0.125$\pm$0.020} & \textit{0.326$\pm$0.025} & \textit{0.048$\pm$0.013} \\
\textit{Network RWR} & \textit{14.4$\pm$2.0} & \textit{0.108$\pm$0.017} & \textit{0.296$\pm$0.015} & \textit{0.034$\pm$0.009} & \textit{13.6$\pm$2.4} & \textit{0.107$\pm$0.021} & \textit{0.301$\pm$0.021} & \textit{0.036$\pm$0.010} \\
\textit{Phen2Gene} & \textit{14.7$\pm$2.3} & \textit{0.121$\pm$0.020} & \textit{0.291$\pm$0.018} & \textit{0.030$\pm$0.008} & \textit{13.6$\pm$2.0} & \textit{0.112$\pm$0.019} & \textit{0.295$\pm$0.019} & \textit{0.031$\pm$0.009} \\
\textit{GADO} & \textit{6.0$\pm$1.0} & \textit{0.039$\pm$0.005} & \textit{0.235$\pm$0.008} & \textit{0.007$\pm$0.002} & \textit{6.3$\pm$1.1} & \textit{0.048$\pm$0.010} & \textit{0.240$\pm$0.007} & \textit{0.007$\pm$0.002} \\
\textit{Phenolyzer} & \textit{17.4$\pm$1.8} & \textit{0.145$\pm$0.015} & \textit{0.349$\pm$0.014} & \textit{0.061$\pm$0.007} & \textit{17.0$\pm$2.5} & \textit{0.142$\pm$0.020} & \textit{0.350$\pm$0.024} & \textit{0.064$\pm$0.015} \\
\textit{GPT-4o} & \textit{18.9$\pm$1.6} & \textit{0.174$\pm$0.013} & \textit{0.360$\pm$0.019} & \textit{0.081$\pm$0.011} & \textit{17.1$\pm$1.7} & \textit{0.158$\pm$0.018} & \textit{0.349$\pm$0.026} & \textit{0.071$\pm$0.014} \\
\bottomrule
\end{tabular}
\caption{Settings~3 and~4 (unseen gene) with run-level uncertainty (mechanism-only). Genes hidden from every training bag; we rank the true disease-genes that fall in the hidden set. Mean$\pm$95\% CI over 10 repeated holdouts. Bold${}={}$best and \underline{underline}${}={}$second among the ranked information-restricted methods (tier~1 without the popularity prior). On these settings the popularity prior and the curated and memorized tiers are held as reference, because each retains the withheld gene's annotations the model was denied.
}
\label{tab:multirun_unseen_genes}
\end{table*}

\section{More architectural ablations}
\label{sec:supervision}
\paragraph{Supervision vs.\ architecture.} To test whether the gain comes from the bag-contrastive
objective or the cross-attention scorer, we cross three scorers with two supervision schemes at the
tuned configuration (Table~\ref{tab:supervision}; one held-out split). Holding the scorer
fixed, swapping the bag-contrastive objective for per-gene positive-unlabeled BCE moves accuracy
only modestly and in \emph{either} direction (MLP-interaction $0.100\!\to\!0.086$; bi-encoder
$0.052\!\to\!0.072$); the contrastive bag objective is therefore not itself the source of the advantage. Its role is to make the cross-attention scorer trainable, and that scorer reaches $0.123$, above every scorer\,$\times$\,supervision alternative.

\begin{table}[h]\centering
\caption{Supervision $\times$ scorer at the tuned configuration (Setting~2 zero-shot AUPRC, one
held-out split). Cross-attention has no per-gene variant (attention is defined over a set).}
\label{tab:supervision}
\begin{tabular}{lcc}
\toprule
Scorer & Bag-contrastive & Per-gene BCE \\
\midrule
\textbf{Cross-attention (ours)} & \textbf{0.123} & - \\
MLP-interaction & 0.100 & 0.086 \\
Bi-encoder & 0.052 & 0.072 \\
\bottomrule
\end{tabular}
\end{table}

\section{Method comparison}
\label{sec:baseline_inputs}
Table~\ref{tab:baseline_inputs} classifies every comparator by what it consumes. Some methods can recall a known association, while others must infer one, and ranking both on a single list would obscure which results are verifiably zero-shot. We therefore categorize each method by how well we can certify that it neither holds memorized associations for the test diseases nor consults databases that contain them.

\textbf{Tier~1} consumes only the free-text description that
exists for any disease or gene that has been clinically characterized and what the model encounters during training is controllable. Therefore its zero-shot status is verifiable end to end. \textbf{Tier~2} reaches genes through a
curated phenotype profile. It requires the disease and genes to have been phenotypically characterized already, which a newly described disease has not been. \textbf{Tier~3} can return the answer directly, either from a curated disease-gene database or
from associations memorized during pretraining, and we cannot hold our test diseases out of either
resource. Therefore tier~3 is reported as reference.

\begin{table*}[h]\centering
\setlength{\tabcolsep}{3pt}\small
\begin{tabular}{l l l c c}
\toprule
Method & Disease-side input & Gene / knowledge resource & \shortstack{Verifiable\\zero-shot} & Tier \\
\midrule
\multicolumn{5}{l}{\textit{Tier 1: minimal knowledge, free-text description only (ranked)}} \\
\textbf{NovaRank (ours)} $+$ abl. & disease description & gene mechanism text & \checkmark & 1 \\
Cosine (MiniLM) / TF-IDF / BM25 & disease description & gene mechanism text & \checkmark & 1 \\
Popularity & none (disease-blind) & training-set gene freq. & \checkmark & 1 \\
\midrule
\multicolumn{5}{l}{\textit{Tier 2: needs a curated phenotype profile, phenotype-mediated (ranked)}} \\
HPO overlap & curated HPO profile & gene-HPO annotations & \checkmark\textsuperscript{$\ast$} & 2 \\
Network RWR & curated HPO profile & HPO seeds $+$ PPI network & \checkmark\textsuperscript{$\ast$} & 2 \\
Phen2Gene & curated HPO profile & gene-phenotype KB & \checkmark\textsuperscript{$\ast$} & 2 \\
GADO & curated HPO profile & gene$\times$HPO expr.\ model & \checkmark\textsuperscript{$\ast$} & 2 \\
\midrule
\multicolumn{5}{l}{\textit{Tier 3: direct disease-to-gene lookup or memorized associations (reference)}} \\
\textit{Phenolyzer} & disease name & curated disease-gene DB & $\times$ & 3 \\
\textit{GPT-4o} & name / description & memorized pretraining & $\times$ & 3 \\
\bottomrule
\end{tabular}
\caption{What each method consumes, and why it is ranked or held as reference. Tier~1 needs only the
free-text disease description that exists even for a brand-new disease. Tier~2 reaches genes through a
curated phenotype profile (a phenotype-to-gene path): it needs the disease to be phenotypically
characterized but does not look up the causal gene directly. Tier~3 can return the held-out disease's
genes directly, through a curated disease-gene database (Phenolyzer) or associations memorized in
pretraining (GPT-4o); its zero-shot status is therefore unverifiable, as we cannot certify the resource
never saw the held-out disease. We rank tiers~1 and~2 and hold tier~3 as reference in the zero-shot
setting. \textsuperscript{$\ast$}Tier~2 is ranked but not perfectly leakage-free: HPO gene-phenotype
annotations are themselves partly derived from known disease-gene links. Network RWR is run HPO-seeded,
taking seeds from the curated phenotype profile rather than from known disease genes. On
Settings~3 and~4 (Table~\ref{tab:multirun_unseen_genes}) the popularity prior joins tier~2 and tier~3
as reference, because there it retains the held-out gene's training associations the model was denied.}
\label{tab:baseline_inputs}
\end{table*}

\section{Alternate Encoders}
\label{section:encoder_experiments}
Re-embedding the same mechanism-only gene and clinical disease text
with alternate encoders and retraining the proposed model preserves the result: zero-shot AUPRC is
$0.105$ with PubMedBERT, $0.077$ with SapBERT, and $0.052$ with BGE-base (FE@1\% $17.8$, $13.5$,
$10.3$), against $0.098$ and $16.7\times$ with MiniLM and $6.9\times$ for untrained cosine
similarity. The biomedical PubMedBERT performs comparably to the general-domain MiniLM, so the gain
lies in our formulation rather than in domain pretraining, and MiniLM, which is unlikely to have
memorized disease-gene links, loses little by being general-domain.

\section{Extended Metrics for Prioritization Performance}
\label{sec:additional_metrics}
Tables~\ref{tab:setting1_full_metrics}--\ref{tab:setting4_full_metrics} give additional per-setting metric breakdown for every method (AUROC, MRR, median rank, and the Recall@$k$ grid).

\section{Biological Validation}
\label{sec:biovalidation}

The top-1\% predictions recover disease-appropriate biology despite the gene descriptions containing no explicit disease information. Glutamatergic and glycinergic signalling, voltage-gated potassium channels, neurotransmitter receptors, and neurotransmitter reuptake are selectively enriched for developmental and epileptic encephalopathy, migraine, motor neuron disease, and ALS. Adrenergic and serotonergic receptor signalling is enriched for hypertension and coronary artery disease, while regulation of alpha-beta T cell activation is most strongly enriched for psoriasis and celiac disease, with weaker enrichment in melanoma. Terms were tested by hypergeometric over-representation of each disease's top-1\% shortlist against the 17,644-gene background with Benjamini–Hochberg correction.

\section{Implementation details}
\label{sec:implementation_details}
The scorer uses $d_k{=}d_v{=}256$ with dropout $0.3$, trained with Adam~\cite{adam} at learning
rate $3\!\times\!10^{-4}$, bag size $b{=}50$, positive ratio $\rho{=}0.1$, margin $m{=}0.2$, and
$M{=}500$ bag pairs per disease. This configuration was fixed by a grid search on a separate set of
repeated holdouts, and every reported result is computed on ten further random splits never
used for selection.

\section{Configuration and Sensitivity}
\label{sec:hyperparams}
Table~\ref{tab:hyperparams} lists the configuration used for every reported result and how
zero-shot FE@1\% responds when each setting is varied. The configuration was fixed by a grid
search on holdout seeds disjoint from the ten reported ones (\appref{sec:statistics}{C}); grid
values are on those selection seeds, so they are comparable with one another but not with
Table~\ref{tab:multirun_main} in absolute terms. Accuracy is flat over a wide range of every
setting, and the chosen values sit on those plateaus.

\begin{table}[h]\centering
\setlength{\tabcolsep}{3pt}\small
\begin{tabular}{l c p{3.6cm}}
\toprule
Setting & Value & Setting~2 FE@1\% when varied \\
\midrule
Bag size $b$ & $50$ & $15.7$--$17.2\times$ for $b\in[10,50]$ \\
Positive ratio $\rho$ & $0.1$ & $16.2$--$16.7\times$ for $\rho\le0.1$; $15.1\times$ at $0.3$ \\
Margin $m$ & $0.2$ & $16.1\times$ vs.\ $13.9\times$ at $m{=}0.4$\textsuperscript{$\dagger$} \\
Bag pairs / disease $M$ & $500$ & $12.2$, $16.4$, $19.0$, $19.2\times$ for $M{=}100$--$1000$\textsuperscript{$\dagger$} \\
Learning rate & $3{\times}10^{-4}$ & above $10^{-4}$\textsuperscript{$\dagger$} \\
Labelled positives $|\mathcal{P}_d|$ & $150$ & ${\ge}14.4\times$ for $|\mathcal{P}_d|\in[50,300]$ \\
$d_k{=}d_v$; dropout & $256$; $0.3$ & -- \\
\bottomrule
\end{tabular}
\caption{Configuration and sensitivity. $\dagger$\,From the selection grid. Bag size: \appref{sec:bagsize}{Q}; positive ratio: \appref{sec:rho}{V}; label depth: \appref{sec:topk}{U}.}
\label{tab:hyperparams}
\end{table}

\section{Popularity-Controlled Evaluation}
\label{sec:popcontrol}

\paragraph{The signal survives inside popularity strata.} We split the $17{,}644$ genes into ten
equal-sized strata by the prior and recomputed enrichment within each, taking the top $1\%$ of the
stratum. Because the prior is an integer count over the training diseases and most genes are never a
training positive, the eight lowest strata consist entirely of genes with a popularity prior of zero:
within them the prior carries no information and scores at chance, while the NovaRank model does not.

\begin{table}[h]\centering
\setlength{\tabcolsep}{4pt}\small
\begin{tabular}{c r r r r}
\toprule
Stratum & Prior (mean) & Positives & FE@1\% model & FE@1\% prior \\
\midrule
0 & 0.00 & 6.4 & 3.55$\pm$1.24 & 0.87$\pm$0.37 \\
1 & 0.00 & 7.3 & 6.28$\pm$1.60 & 1.12$\pm$0.41 \\
2 & 0.00 & 6.2 & 2.82$\pm$1.29 & 0.33$\pm$0.23 \\
3 & 0.00 & 6.4 & 4.12$\pm$1.68 & 0.37$\pm$0.25 \\
4 & 0.00 & 7.3 & 3.75$\pm$1.26 & 1.05$\pm$0.37 \\
5 & 0.00 & 6.4 & 6.84$\pm$1.79 & 0.37$\pm$0.25 \\
6 & 0.00 & 7.0 & 4.47$\pm$2.26 & 1.25$\pm$0.43 \\
7 & 0.00 & 7.2 & 7.72$\pm$2.28 & 0.92$\pm$0.36 \\
8 & 0.24 & 16.5 & 7.77$\pm$1.63 & 10.02$\pm$0.75 \\
9 & 1.80 & 79.4 & 6.08$\pm$0.92 & 3.79$\pm$0.51 \\
\bottomrule
\end{tabular}
\caption{Setting-2 enrichment computed \emph{within} equal-sized popularity strata, mean$\pm$95\% CI
over ten repeated holdouts. Strata 0--7 contain only genes the prior scores at zero, so every gene in
them is equally unstudied. The model is $2.8$ to $7.7\times$ enriched there while the prior sits at
chance, which is the result an explanation based on study bias alone cannot produce.}
\label{tab:popstrata}
\end{table}

\section{Per-Disease Results}
\label{sec:perdisease}
Table~\ref{tab:perdisease} gives the full distribution for all $47$ diseases, each averaged over the runs in which it was held out.

\section{GPT-4o Baseline Protocol}
\label{sec:llmprotocol}

\paragraph{Protocol.} Model \texttt{gpt-4o}, temperature $0$, response format
\texttt{json\_object}, one call per disease per variant, $K=200$ genes requested. The system message
is: \emph{``You are an expert medical geneticist. Given a disease, you identify the human
protein-coding genes most likely to be causally associated with it, ranked by confidence, using
official HGNC gene symbols.''} The user message supplies either
\emph{``Disease: $\langle$name$\rangle$; Clinical description: $\langle$description$\rangle$''}
(the \emph{disease-name} variant) or \emph{``Clinical description of a disease:
$\langle$description$\rangle$''}, followed by \emph{``List the $K$ human genes most likely to be associated
with this disease, ranked from most to least likely. Use official HGNC gene symbols only \ldots\
Respond ONLY as JSON \ldots''}. A symbol returned at rank $j$ is scored $(K-j+1)/K$. Symbols are
upper-cased and matched against our $17{,}644$-gene universe; unmatched or hallucinated symbols are dropped.

\paragraph{LLM failure modes.} API queries returned a median of $230$ symbols per
disease (range $180$ to $1{,}949$), of which $26.7\%$ matched our universe. Eight and six diseases
respectively produced a refusal or an unparsable response and contribute an empty ranking. Only a
minority of the returned symbols are usable: many do not correspond to any real gene and were
removed, and some valid symbols fall outside our protein-coding universe. The effective list is
therefore about $52$ in-universe genes per disease.

\section{Mechanism only gene description filtering}
\label{sec:leakageaudit}

\paragraph{The gene-text blocklist.} A pathway or Gene Ontology term is dropped if its name matches
"disease | disorder | syndrome | cancer | carcinoma | tumor |
tumour | neoplas | sarcoma | leukemia | leukaemia |
lymphoma | melanoma | glioma | adenoma | diabet |
alzheimer | parkinson | huntington | amyotrophic |
sclerosis | epilepsy | seizure | schizophren |
depress | autism | asthma | arthritis | hepatitis |
cardiomyopathy | atheroscleros | obesity |
infection | viral | prion | myocarditis |
copy number variation | deletion syndrome
 | encephalopath ", case-insensitive, applied after truncation to the top five
pathways and top ten GO terms per gene. We also verified that no disease description contains a
gene symbol: searching each description for every universe symbol of at least four characters as a
whole word finds none. \appref{sec:namestrip}{R} goes further and removes gene symbols and disease
names from the inputs altogether.

\section{Data sources and compute}
\label{sec:provenance}

\paragraph{Data} All disease descriptions, disease-gene association scores and disease
identifiers come from the Open Targets Platform, retrieved on 2 April 2026 through the v4 GraphQL API.
Gene annotations (symbol, full name, biotype, pathway membership aggregated from KEGG, Reactome,
WikiPathways and PID, and Gene Ontology terms) come from MyGene.info, retrieved the same day. The HPO
gene-phenotype annotations used by the curated baselines come from the Human Phenotype Ontology
release current at that date.

\paragraph{Gene universe.} The universe is the $17{,}644$ genes for which MyGene.info returned a
usable annotation record at retrieval time.

\paragraph{Model size and compute.} The scorer and head together hold  three $384\times256$ projections $\bm W_q,\bm W_k,\bm W_v$ at $98{,}304$ each, and a
two-layer head of $32{,}768+128$ weights. The sentence encoder is frozen and contributes no trainable
parameters. Each model trains in roughly $45$ minutes on one Apple M-series GPU through the PyTorch
MPS backend at the reported configuration, and the full reported grid is $100$ models (ten holdouts
$\times$ five architectures $\times$ full and gene-holdout variants), about $75$ GPU-hours. The
GPT-4o baseline is $94$ API calls in total, two per disease, at temperature $0$.

\section{Bag-Size Sweep}
\label{sec:bagsize}
Accuracy rises from $b=2$ to a maximum at $b=20$ and falls
away steadily to $b=200$ (three random holdout seeds per bag size).

\begin{table}[H]\centering
\setlength{\tabcolsep}{4pt}\small
\begin{tabular}{r r r r r}
\toprule
$b$ & $k_+$ & $\rho_{\text{eff}}$ & AUPRC & FE@1\% \\
\midrule
\multicolumn{5}{l}{\textit{Positive rate not held fixed}} \\
2 & 1 & 0.50 & 0.058$\pm$0.044 & 11.5$\pm$6.2 \\
5 & 1 & 0.20 & 0.072$\pm$0.025 & 13.8$\pm$4.4 \\
\midrule
\multicolumn{5}{l}{\textit{Controlled curve (Positive rate held fixed)}} \\
10 & 1 & 0.10 & 0.085$\pm$0.021 & 15.8$\pm$4.6 \\
20 & 2 & 0.10 & \textbf{0.097}$\pm$0.039 & \textbf{17.2}$\pm$6.1 \\
50 & 5 & 0.10 & 0.087$\pm$0.056 & 15.7$\pm$7.1 \\
100 & 10 & 0.10 & 0.070$\pm$0.069 & 13.6$\pm$7.8 \\
200 & 20 & 0.10 & 0.061$\pm$0.060 & 12.2$\pm$8.7 \\

\bottomrule
\end{tabular}
\caption{Setting-2 accuracy against training bag size at the tuned configuration, mean$\pm$95\% CI
over three random holdout seeds. The controlled curve holds the positive rate at exactly $0.1$; the
first two rows raise it to $0.5$ and $0.2$, because $k_+$ cannot fall below one.}
\label{tab:bagsize}
\end{table}

\section{Name-Stripped Inputs}
\label{sec:namestrip}
A frozen encoder could in principle carry disease-gene associations through names alone: the
symbol \emph{SCN2A} in a gene text, or the name of a disease in its query. We therefore re-embedded
the inputs with names removed and retrained the model from scratch on the same ten holdouts. Gene
texts drop the HGNC symbol (``alpha-1-B glycoprotein is a protein-coding gene\ldots'' instead of
``Gene A1BG (alpha-1-B glycoprotein) is a protein-coding\ldots''), and in the strictest condition
the full gene name as well, leaving only the biotype, pathways and GO terms. Disease texts drop the
disease name from the template and from the body of the description. Cosine similarity is
recomputed on the same stripped embeddings, so each row compares like with like.

\begin{table*}[t]\centering
\setlength{\tabcolsep}{2pt}\small
\begin{tabular}{l ccc cc}
\toprule
Gene / disease text & FE@1\% & R@100 & AUPRC & \multicolumn{2}{c}{Cosine} \\
\cmidrule(lr){5-6}
 & & & & FE & AUPRC \\
\midrule
original / original & 16.6$\pm$0.8 & 0.124$\pm$0.007 & 0.098$\pm$0.010 & 6.9 & 0.031 \\
no symbol / original & 17.0$\pm$1.2 & 0.126$\pm$0.009 & 0.096$\pm$0.009 & 7.5 & 0.033 \\
original / no name & 16.5$\pm$1.3 & 0.120$\pm$0.009 & 0.094$\pm$0.010 & 6.4 & 0.029 \\
no symbol / no name & 16.6$\pm$1.1 & 0.121$\pm$0.006 & 0.094$\pm$0.005 & 7.1 & 0.031 \\
\shortstack[l]{no symbol or full name\\\ / no name} & 15.1$\pm$1.5 & 0.112$\pm$0.011 & 0.086$\pm$0.010 & 5.9 & 0.027 \\
\bottomrule
\end{tabular}
\caption{Setting~2 after retraining on name-stripped inputs, mean$\pm$95\% CI over the ten
holdouts. The first row is a matched control retrained alongside the others. Popularity, which uses
no text, scores FE@1\% $14.9$, R@100 $0.097$ and AUPRC $0.065$ on every row.}
\label{tab:namestrip}
\end{table*}

Removing gene symbols, disease names, or both leaves FE@1\% unchanged ($16.5$--$17.0\times$ against
$16.6\times$) and keeps at least $96\%$ of AUPRC. With both removed, the AUPRC margin over the
popularity prior is $+0.023$ (disease-level $95\%$ interval $[0.004,\,0.043]$), close to the
$+0.026$ of the matched control with names present. Removing the full gene names as well, which also deletes genuine functional
information (``sodium channel, voltage-gated, type II''), still keeps $91\%$ of FE@1\% and $88\%$
of AUPRC, and the model stays more than $2.5\times$ above cosine similarity on the same embeddings.
Names are therefore not the channel through which the model ranks genes; it ranks them by matching
pathway and process annotations to the clinical description.

\section{Pleiotropy Injection}
\label{sec:pleiotropy}
Proposition~\ref{prop:gap} predicts that the expected dense-minus-sparse positive gap is
$k_+(1-q_d)$, where $q_d$ is the fraction of hard negatives that are truly associated with $d$.
We test this directly by controlling $q_d$. For each training disease we split its hard-negative
pool into genes that do and do not appear in $d$'s extended Open Targets association list
(beyond the $150$ labelled), and draw a fraction $q$ of each sparse bag's hard negatives from the
first part.

\begin{table*}[t]\centering
\setlength{\tabcolsep}{2.5pt}\small
\begin{tabular}{l c ccc}
\toprule
Condition & $q_d$ & FE@1\% & R@100 & AUPRC \\
\midrule
No hard negatives & -- & 16.6$\pm$1.2 & 0.117$\pm$0.010 & 0.080$\pm$0.008 \\
Paper model & 0.12 & 16.7$\pm$1.1 & 0.123$\pm$0.009 & 0.098$\pm$0.009 \\
\midrule
Injected & 0.00 & 17.4$\pm$1.2 & 0.131$\pm$0.009 & 0.102$\pm$0.012 \\
Injected & 0.23 & 16.4$\pm$1.1 & 0.122$\pm$0.009 & 0.093$\pm$0.008 \\
Injected & 0.46 & 13.8$\pm$1.2 & 0.097$\pm$0.012 & 0.076$\pm$0.010 \\
Injected & 0.70 & 10.5$\pm$2.1 & 0.076$\pm$0.017 & 0.065$\pm$0.012 \\
Injected & 0.93 & 9.7$\pm$1.5 & 0.069$\pm$0.012 & 0.059$\pm$0.012 \\
\bottomrule
\end{tabular}
\caption{Setting~2 against the realised hard-negative contamination $q_d$, mean$\pm$95\% CI over the
ten holdouts.}
\label{tab:pleiotropy}
\end{table*}

Accuracy decreases monotonically as $q_d$ increases, the ordering Eq.~\eqref{eq:gap} predicts, and
the paper model's natural contamination ($q_d{\approx}0.12$) lies between the uncontaminated
($q_d{=}0$) and lightly contaminated ($0.23$) conditions. Natural pleiotropy in this corpus is
therefore far from the regime in which the contrast weakens; eliminating it entirely changes FE@1\%
only from $16.7\times$ to $17.4\times$.

\section{Disease-Family Holdouts}
\label{sec:familyholdout}
Random disease holdouts can place a disease in the test set while a close relative stays in
training. Transfer between related diseases is the intended mechanism, but to bound how much of
the result depends on it we grouped the $47$ diseases into $18$ families of two or three, using the
Open Targets disease ontology, and held each family out as a unit, so that no disease is ever
evaluated with a relative in training. Each family was held out under three seeds and compared
with random holdouts over the same three seeds.

\begin{table}[h]\centering
\setlength{\tabcolsep}{3pt}\small
\begin{tabular}{l cccc}
\toprule
& \multicolumn{2}{c}{NovaRank} & & \\
\cmidrule(lr){2-3}
Metric & Random & Family & Popularity & Cosine \\
\midrule
FE@1\% & 16.8 & 14.9 & 13.6 & 7.1 \\
R@100 & 0.123 & 0.107 & 0.087 & 0.050 \\
AUPRC & 0.095 & 0.081 & 0.057 & 0.031 \\
\bottomrule
\end{tabular}
\caption{Setting~2 under family holdouts, averaged over all $47$ diseases and three seeds.
Popularity is fitted on the same family-out training sets.}
\label{tab:familyholdout}
\end{table}

Holding out whole families keeps $89\%$ of FE@1\%, $87\%$ of Recall@100 and $85\%$ of AUPRC. The
model beats cosine similarity on $35$ of $47$ diseases ($p<10^{-6}$), and on the same splits it
stays above the popularity prior on every metric, significantly on AUPRC ($+0.024$, disease-level
$95\%$ interval $[0.008,\,0.042]$, $p<0.001$). The zero-shot result is therefore not carried by
close relatives in training.

\section{Sensitivity to Label Depth}
\label{sec:topk}
We label each disease's top $150$ Open Targets genes as positive. To test whether the result depends
on that depth, we refreshed each disease's association list to $300$ genes and rebuilt the labels
at $K\in\{50,100,150,200,250,300\}$, each with a fresh $80/20$ train/test split of the positives,
and retrained on the ten holdouts. Because the split is redrawn, the $K{=}150$ row differs slightly
from Table~\ref{tab:multirun_main}.

\begin{table*}[h]\centering
\setlength{\tabcolsep}{4pt}\small
\begin{tabular}{r ccc cc cc c}
\toprule
& \multicolumn{3}{c}{NovaRank} & \multicolumn{2}{c}{Popularity} & \multicolumn{2}{c}{Cosine} & Wins vs. \\
\cmidrule(lr){2-4}\cmidrule(lr){5-6}\cmidrule(lr){7-8}
$K$ & FE@1\% & R@100 & AUPRC & FE@1\% & AUPRC & FE@1\% & AUPRC & cosine \\
\midrule
50 & 23.2$\pm$3.4 & 0.186$\pm$0.029 & 0.086$\pm$0.021 & 23.1 & 0.044 & 10.8 & 0.026 & 37/47 \\
100 & 19.5$\pm$1.6 & 0.152$\pm$0.017 & 0.100$\pm$0.017 & 18.4 & 0.058 & 8.5 & 0.030 & 40/47 \\
150 & 17.3$\pm$1.1 & 0.132$\pm$0.013 & 0.102$\pm$0.012 & 16.0 & 0.076 & 7.1 & 0.031 & 41/47 \\
200 & 15.8$\pm$0.9 & 0.114$\pm$0.010 & 0.105$\pm$0.010 & 14.7 & 0.090 & 6.0 & 0.033 & 41/47 \\
250 & 15.3$\pm$0.8 & 0.109$\pm$0.007 & 0.114$\pm$0.008 & 14.1 & 0.104 & 5.3 & 0.036 & 41/47 \\
300 & 14.4$\pm$0.8 & 0.101$\pm$0.007 & 0.121$\pm$0.010 & 12.9 & 0.116 & 4.8 & 0.038 & 41/47 \\
\bottomrule
\end{tabular}
\caption{Setting~2 against the number of labelled positives $K$ per disease, mean$\pm$95\% CI over
ten holdouts. ``Wins'' counts diseases on which NovaRank's FE@1\% exceeds cosine similarity's
(disease-level Wilcoxon $p<10^{-6}$ at every $K$).}
\label{tab:topk}
\end{table*}

The result is stable across a six-fold range of label depth. FE@1\% stays at or above $14.4\times$
and AUPRC rises from $0.086$ to $0.121$ as more true genes are labelled, the expected behaviour of a
positive-unlabeled ranker whose unlabelled top genes become labelled. The model's FE@1\% mean is
above the popularity prior's at every $K$, and it beats cosine similarity on $37$ to $41$ of $47$
diseases throughout. The reported results therefore do not depend on the choice of $K{=}150$.

\section{Sensitivity to the Positive Ratio}
\label{sec:rho}
The positive ratio $\rho$ sets how many labelled positives a dense bag holds ($k_+=\lceil\rho b\rceil$
with $b{=}50$). We retrained at five values on the ten holdouts.

\begin{table}[h]\centering
\setlength{\tabcolsep}{2.5pt}\small
\begin{tabular}{r r ccc c}
\toprule
$\rho$ & $k_+$ & FE@1\% & R@100 & AUPRC & $p$ \\
\midrule
0.04 & 2 & 16.2$\pm$1.4 & 0.121$\pm$0.011 & 0.090$\pm$0.009 & 0.69 \\
0.06 & 3 & 16.7$\pm$1.2 & 0.128$\pm$0.011 & 0.097$\pm$0.009 & 0.32 \\
\textbf{0.10} & \textbf{5} & 16.7$\pm$1.1 & 0.123$\pm$0.009 & 0.098$\pm$0.009 & -- \\
0.20 & 10 & 15.8$\pm$1.3 & 0.117$\pm$0.011 & 0.094$\pm$0.010 & ${<}0.001$ \\
0.30 & 15 & 15.1$\pm$1.3 & 0.112$\pm$0.011 & 0.089$\pm$0.011 & ${<}0.001$ \\
\bottomrule
\end{tabular}
\caption{Setting~2 against the positive ratio $\rho$ (bold: paper setting), mean$\pm$95\% CI over
ten holdouts. $p$: paired test of the FE@1\% difference from $\rho{=}0.1$.}
\label{tab:rho}
\end{table}

$\rho{=}0.1$ sits at the top of a plateau: accuracy is flat for $\rho\le0.1$ and declines
significantly once dense bags carry more positives, consistent with Assumption~\ref{ass:sparsity},
under which a smaller labelled fraction keeps the dense bag's contrast against unlabelled
background clean. The margin and the number of bag pairs were set on the selection grid
(Table~\ref{tab:hyperparams}): $m{=}0.2$ beats $0.4$ ($16.1\times$ vs.\ $13.9\times$), and
accuracy plateaus from $500$ bag pairs per disease ($19.0\times$ vs.\ $19.2\times$ at $1000$ on the
selection seeds).

\section{Gene-Level Attention}
\label{sec:attnanalysis}
Every metric in this paper is computed on per-gene scores, so the evaluation already tests the
attention weights directly; by Lemma~\ref{lem:rankinv} the weights learned on $50$-gene bags and the
weights over the whole universe order genes identically. Dense and sparse bags differ only in their
positive slots, so raising $\pi(B^+)$ over $\pi(B^-)$ can only be achieved by moving attention onto
positives. The following statistics, computed on the held-out diseases of the ten reported runs,
confirm this:
\begin{itemize}
\item Over the whole universe, a disease's labelled positives receive a median $2.5\times$ the
attention of the median unlabelled gene, and more than it on all $47$ diseases.
\item In training-style bags ($b{=}50$, five positives $=10\%$ of the slots), positives receive
$30\%$ of the attention mass, three times their uniform share, and the most-attended gene is a
positive $62\%$ of the time, against $54\%$ for the model without disease conditioning
($31/47$ diseases, $p<0.001$).
\item A disease's positives receive $1.5\times$ more attention under their own disease's query
than under other diseases' queries (higher on $38/47$ diseases, $p<10^{-8}$); without disease
conditioning this ratio is $1$ by construction.
\end{itemize}
For held-out developmental and epileptic encephalopathy, $19$ of the top $20$ genes are known
disease genes, led by GABA-A receptor subunits and the ion channels SCN1A, SCN2A and CACNA1A.
Attention therefore operates over genes rather than words, and concentrates on each disease's
known genes.

\section{Transfer, Polygenicity and Description Length}
\label{sec:transfer}
\paragraph{Dissimilar diseases.} The model transfers what it learns on training diseases to new
ones. To test diseases with no close relative, we ranked each held-out disease by the similarity of
its description embedding to that of its nearest training disease. On the quarter of held-out
diseases least similar to any training disease, the model reaches $10.2\times$ FE@1\%, above cosine
similarity ($7.2\times$) and on par with curated HPO overlap ($10.0\times$). Transfer between
related diseases is also clinically meaningful: cerebral palsy, long thought non-genetic, shares
genes with neurodevelopmental disorders, and the model ranks it at $31\times$
(Table~\ref{tab:perdisease}).

\paragraph{Polygenicity.} All $47$ diseases have $150$ labelled genes, and $42$ of $46$ with GWAS
data have more than $100$ GWAS-associated genes (median $644$). FE@1\% does not decline with the
number of GWAS genes (Spearman $0.05$, $p{=}0.72$; tertiles $16.8$, $16.2$ and $17.7\times$), and
highly polygenic diseases score above the $16.7\times$ average: major depressive disorder $43\times$,
bipolar disorder $37\times$, type~2 diabetes $27\times$. Sparsity still holds for them
(Sec.~\ref{sec:formulation}).

\paragraph{Description length.} Clinical descriptions range from $40$ to $794$ characters (median
$252$). Length does not predict accuracy (Spearman $\rho{=}{-}0.02$ with FE@1\%, $p{=}0.91$;
$-0.10$ with AUPRC, $p{=}0.51$), so the model does not require long descriptions.

\begin{table*}[h]\centering
\setlength{\tabcolsep}{2pt}\small
\begin{tabular}{l rrrrr}
\toprule
Method & AUROC$\uparrow$ & MRR$\uparrow$ & R@10$\uparrow$ & R@50$\uparrow$ & MedRank$\downarrow$ \\
\midrule
\textbf{NovaRank (ours)} & 0.742$\pm$0.007 & \textbf{0.577$\pm$0.033} & \textbf{0.093$\pm$0.005} & \textbf{0.172$\pm$0.008} & 2919$\pm$213 \\
\quad $-$ hard negatives & 0.728$\pm$0.007 & 0.275$\pm$0.022 & 0.039$\pm$0.005 & 0.121$\pm$0.010 & 2822$\pm$175 \\
\quad $-$ conditioning & 0.723$\pm$0.008 & 0.202$\pm$0.035 & 0.018$\pm$0.002 & 0.060$\pm$0.005 & 3301$\pm$208 \\
\quad $-$ bi-encoder & \textbf{0.753$\pm$0.005} & 0.178$\pm$0.035 & 0.018$\pm$0.003 & 0.061$\pm$0.007 & 2595$\pm$143 \\
\quad $-$ mean-pool & 0.669$\pm$0.008 & 0.120$\pm$0.042 & 0.017$\pm$0.006 & 0.040$\pm$0.013 & 4461$\pm$212 \\
Cosine & 0.634$\pm$0.006 & 0.092$\pm$0.010 & 0.007$\pm$0.001 & 0.029$\pm$0.003 & 5502$\pm$196 \\
TF-IDF & 0.556$\pm$0.006 & 0.027$\pm$0.004 & 0.002$\pm$0.001 & 0.011$\pm$0.002 & 8637$\pm$260 \\
BM25 & 0.551$\pm$0.006 & 0.043$\pm$0.005 & 0.003$\pm$0.001 & 0.013$\pm$0.002 & 8840$\pm$245 \\
Popularity & 0.747$\pm$0.011 & 0.132$\pm$0.026 & 0.013$\pm$0.002 & 0.055$\pm$0.005 & \textbf{2258$\pm$207} \\
\midrule
\multicolumn{6}{l}{\textit{Reference - curated or memorized knowledge (not ranked)}} \\
HPO overlap & \textit{0.664$\pm$0.005} & \textit{0.359$\pm$0.033} & \textit{0.037$\pm$0.002} & \textit{0.080$\pm$0.006} & \textit{4664$\pm$123} \\
Network RWR & \textit{0.679$\pm$0.007} & \textit{0.303$\pm$0.026} & \textit{0.032$\pm$0.002} & \textit{0.065$\pm$0.004} & \textit{4370$\pm$176} \\
Phen2Gene & \textit{0.708$\pm$0.007} & \textit{0.284$\pm$0.044} & \textit{0.033$\pm$0.005} & \textit{0.066$\pm$0.006} & \textit{3847$\pm$170} \\
GADO & \textit{0.631$\pm$0.009} & \textit{0.142$\pm$0.024} & \textit{0.008$\pm$0.001} & \textit{0.019$\pm$0.003} & \textit{5403$\pm$202} \\
Phenolyzer & \textit{0.730$\pm$0.008} & \textit{0.523$\pm$0.028} & \textit{0.060$\pm$0.004} & \textit{0.094$\pm$0.006} & \textit{3531$\pm$153} \\
GPT-4o & \textit{0.562$\pm$0.003} & \textit{0.707$\pm$0.033} & \textit{0.091$\pm$0.004} & \textit{0.124$\pm$0.006} & \textit{9376$\pm$147} \\
\bottomrule
\end{tabular}
\caption{Full metric breakdown, Setting~1 (seen disease, held-out label genes) (ten repeated holdouts; mean$\pm$95\% CI). Bold${}={}$best among ranked (no-curation) methods per column; curated tools (\emph{italic}) are unranked reference. (Sec.~\ref{sec:additional_metrics}).}
\label{tab:setting1_full_metrics}
\end{table*}

\begin{table*}[h]\centering
\setlength{\tabcolsep}{2pt}\small
\begin{tabular}{l rrrrr}
\toprule
Method & AUROC$\uparrow$ & MRR$\uparrow$ & R@10$\uparrow$ & R@50$\uparrow$ & MedRank$\downarrow$ \\
\midrule
\textbf{NovaRank (ours)} & 0.711$\pm$0.012 & \textbf{0.453$\pm$0.060} & \textbf{0.021$\pm$0.003} & \textbf{0.080$\pm$0.009} & 3589$\pm$315 \\
\quad $-$ hard negatives & 0.698$\pm$0.010 & 0.439$\pm$0.076 & 0.017$\pm$0.002 & 0.069$\pm$0.007 & 3513$\pm$319 \\
\quad $-$ conditioning & 0.706$\pm$0.009 & 0.385$\pm$0.049 & 0.012$\pm$0.001 & 0.048$\pm$0.006 & 3914$\pm$223 \\
\quad $-$ bi-encoder & 0.708$\pm$0.022 & 0.326$\pm$0.116 & 0.010$\pm$0.003 & 0.039$\pm$0.005 & 3597$\pm$516 \\
\quad $-$ mean-pool & 0.647$\pm$0.021 & 0.162$\pm$0.064 & 0.007$\pm$0.003 & 0.029$\pm$0.012 & 4946$\pm$614 \\
Cosine & 0.623$\pm$0.010 & 0.307$\pm$0.026 & 0.007$\pm$0.001 & 0.028$\pm$0.003 & 5688$\pm$301 \\
TF-IDF & 0.546$\pm$0.011 & 0.149$\pm$0.036 & 0.003$\pm$0.001 & 0.013$\pm$0.002 & 8414$\pm$341 \\
BM25 & 0.543$\pm$0.010 & 0.181$\pm$0.046 & 0.004$\pm$0.001 & 0.015$\pm$0.003 & 8492$\pm$329 \\
Popularity & \textbf{0.753$\pm$0.016} & 0.369$\pm$0.067 & 0.012$\pm$0.001 & 0.053$\pm$0.005 & \textbf{2332$\pm$351} \\
\midrule
\multicolumn{6}{l}{\textit{Reference - curated or memorized knowledge (not ranked)}} \\
HPO overlap & \textit{0.672$\pm$0.009} & \textit{0.694$\pm$0.067} & \textit{0.030$\pm$0.003} & \textit{0.080$\pm$0.007} & \textit{4617$\pm$275} \\
Network RWR & \textit{0.677$\pm$0.010} & \textit{0.609$\pm$0.058} & \textit{0.023$\pm$0.002} & \textit{0.067$\pm$0.006} & \textit{4237$\pm$294} \\
Phen2Gene & \textit{0.711$\pm$0.010} & \textit{0.494$\pm$0.072} & \textit{0.021$\pm$0.003} & \textit{0.064$\pm$0.007} & \textit{3731$\pm$252} \\
GADO & \textit{0.632$\pm$0.016} & \textit{0.260$\pm$0.055} & \textit{0.006$\pm$0.001} & \textit{0.017$\pm$0.003} & \textit{5302$\pm$382} \\
Phenolyzer & \textit{0.730$\pm$0.010} & \textit{0.837$\pm$0.035} & \textit{0.038$\pm$0.003} & \textit{0.096$\pm$0.007} & \textit{3282$\pm$221} \\
GPT-4o & \textit{0.563$\pm$0.004} & \textit{0.890$\pm$0.033} & \textit{0.048$\pm$0.002} & \textit{0.125$\pm$0.006} & \textit{8393$\pm$104} \\
\bottomrule
\end{tabular}
\caption{Full metric breakdown, Setting~2 (unseen / zero-shot disease) (ten repeated holdouts; mean$\pm$95\% CI). Bold${}={}$best among ranked (no-curation) methods per column; curated tools (\emph{italic}) are unranked reference. (Sec.~\ref{sec:additional_metrics}).}
\label{tab:setting2_full_metrics}
\end{table*}

\begin{table*}[h]\centering
\setlength{\tabcolsep}{2pt}\small
\begin{tabular}{l rrrrr}
\toprule
Method & AUROC$\uparrow$ & MRR$\uparrow$ & R@10$\uparrow$ & R@50$\uparrow$ & MedRank$\downarrow$ \\
\midrule
\textbf{NovaRank (ours)} & 0.731$\pm$0.014 & \textbf{0.505$\pm$0.096} & \textbf{0.096$\pm$0.024} & \textbf{0.155$\pm$0.031} & 3379$\pm$336 \\
\quad $-$ hard negatives & 0.727$\pm$0.015 & 0.154$\pm$0.057 & 0.035$\pm$0.010 & 0.112$\pm$0.022 & 3141$\pm$412 \\
\quad $-$ conditioning & 0.724$\pm$0.015 & 0.101$\pm$0.065 & 0.024$\pm$0.013 & 0.070$\pm$0.019 & 3597$\pm$436 \\
\quad $-$ bi-encoder & 0.749$\pm$0.020 & 0.091$\pm$0.047 & 0.018$\pm$0.008 & 0.062$\pm$0.019 & 2828$\pm$450 \\
\quad $-$ mean-pool & 0.670$\pm$0.020 & 0.059$\pm$0.040 & 0.016$\pm$0.012 & 0.053$\pm$0.017 & 4504$\pm$423 \\
Cosine & 0.638$\pm$0.015 & 0.058$\pm$0.018 & 0.007$\pm$0.004 & 0.031$\pm$0.005 & 5430$\pm$404 \\
TF-IDF & 0.559$\pm$0.008 & 0.020$\pm$0.013 & 0.002$\pm$0.002 & 0.015$\pm$0.003 & 8316$\pm$344 \\
BM25 & 0.554$\pm$0.008 & 0.026$\pm$0.015 & 0.004$\pm$0.002 & 0.018$\pm$0.005 & 8473$\pm$315 \\
Popularity & \textbf{0.920$\pm$0.007} & 0.188$\pm$0.107 & 0.030$\pm$0.014 & 0.112$\pm$0.025 & \textbf{647$\pm$83} \\
\midrule
\multicolumn{6}{l}{\textit{Reference - curated or memorized knowledge (not ranked)}} \\
HPO overlap & \textit{0.677$\pm$0.010} & \textit{0.258$\pm$0.054} & \textit{0.050$\pm$0.009} & \textit{0.099$\pm$0.015} & \textit{4391$\pm$329} \\
Network RWR & \textit{0.695$\pm$0.014} & \textit{0.226$\pm$0.045} & \textit{0.044$\pm$0.010} & \textit{0.082$\pm$0.015} & \textit{4047$\pm$251} \\
Phen2Gene & \textit{0.723$\pm$0.012} & \textit{0.190$\pm$0.049} & \textit{0.035$\pm$0.010} & \textit{0.082$\pm$0.017} & \textit{3778$\pm$341} \\
GADO & \textit{0.632$\pm$0.008} & \textit{0.060$\pm$0.026} & \textit{0.007$\pm$0.004} & \textit{0.017$\pm$0.005} & \textit{5686$\pm$256} \\
Phenolyzer & \textit{0.748$\pm$0.012} & \textit{0.417$\pm$0.056} & \textit{0.083$\pm$0.007} & \textit{0.113$\pm$0.011} & \textit{3072$\pm$334} \\
GPT-4o & \textit{0.570$\pm$0.006} & \textit{0.552$\pm$0.046} & \textit{0.104$\pm$0.011} & \textit{0.139$\pm$0.012} & \textit{8576$\pm$297} \\
\bottomrule
\end{tabular}
\caption{Full metric breakdown, Setting~3 (seen disease $\times$ unseen gene) (ten repeated holdouts; mean$\pm$95\% CI). Bold${}={}$best among ranked (no-curation) methods per column; curated tools (\emph{italic}) are unranked reference. (Sec.~\ref{sec:additional_metrics}).}
\label{tab:setting3_full_metrics}
\end{table*}

\begin{table*}[h]\centering
\setlength{\tabcolsep}{2pt}\small
\begin{tabular}{l rrrrr}
\toprule
Method & AUROC$\uparrow$ & MRR$\uparrow$ & R@10$\uparrow$ & R@50$\uparrow$ & MedRank$\downarrow$ \\
\midrule
\textbf{NovaRank (ours)} & 0.707$\pm$0.012 & \textbf{0.223$\pm$0.072} & \textbf{0.044$\pm$0.016} & \textbf{0.093$\pm$0.021} & 3955$\pm$241 \\
\quad $-$ hard negatives & 0.696$\pm$0.014 & 0.115$\pm$0.050 & 0.022$\pm$0.007 & 0.077$\pm$0.014 & 3794$\pm$243 \\
\quad $-$ conditioning & 0.702$\pm$0.015 & 0.072$\pm$0.036 & 0.018$\pm$0.012 & 0.056$\pm$0.014 & 4138$\pm$360 \\
\quad $-$ bi-encoder & 0.702$\pm$0.021 & 0.088$\pm$0.069 & 0.015$\pm$0.011 & 0.043$\pm$0.015 & 4030$\pm$585 \\
\quad $-$ mean-pool & 0.648$\pm$0.015 & 0.056$\pm$0.042 & 0.013$\pm$0.010 & 0.039$\pm$0.018 & 5038$\pm$500 \\
Cosine & 0.627$\pm$0.020 & 0.064$\pm$0.024 & 0.008$\pm$0.003 & 0.031$\pm$0.008 & 5559$\pm$472 \\
TF-IDF & 0.544$\pm$0.010 & 0.030$\pm$0.020 & 0.003$\pm$0.003 & 0.012$\pm$0.005 & 8566$\pm$471 \\
BM25 & 0.542$\pm$0.010 & 0.035$\pm$0.022 & 0.004$\pm$0.003 & 0.016$\pm$0.005 & 8646$\pm$497 \\
Popularity & \textbf{0.757$\pm$0.017} & 0.082$\pm$0.045 & 0.014$\pm$0.009 & 0.065$\pm$0.014 & \textbf{2264$\pm$368} \\
\midrule
\multicolumn{6}{l}{\textit{Reference - curated or memorized knowledge (not ranked)}} \\
HPO overlap & \textit{0.671$\pm$0.018} & \textit{0.359$\pm$0.083} & \textit{0.053$\pm$0.015} & \textit{0.098$\pm$0.018} & \textit{4368$\pm$535} \\
Network RWR & \textit{0.673$\pm$0.018} & \textit{0.258$\pm$0.065} & \textit{0.039$\pm$0.008} & \textit{0.078$\pm$0.016} & \textit{4369$\pm$419} \\
Phen2Gene & \textit{0.707$\pm$0.020} & \textit{0.200$\pm$0.065} & \textit{0.038$\pm$0.011} & \textit{0.084$\pm$0.021} & \textit{4027$\pm$377} \\
GADO & \textit{0.627$\pm$0.025} & \textit{0.064$\pm$0.030} & \textit{0.008$\pm$0.004} & \textit{0.025$\pm$0.007} & \textit{5637$\pm$618} \\
Phenolyzer & \textit{0.727$\pm$0.019} & \textit{0.422$\pm$0.070} & \textit{0.085$\pm$0.019} & \textit{0.113$\pm$0.020} & \textit{3458$\pm$485} \\
GPT-4o & \textit{0.561$\pm$0.009} & \textit{0.514$\pm$0.094} & \textit{0.098$\pm$0.015} & \textit{0.124$\pm$0.018} & \textit{9021$\pm$399} \\
\bottomrule
\end{tabular}
\caption{Full metric breakdown, Setting~4 (unseen disease $\times$ unseen gene) (ten repeated holdouts; mean$\pm$95\% CI). Bold${}={}$best among ranked (no-curation) methods per column; curated tools (\emph{italic}) are unranked reference. (Sec.~\ref{sec:additional_metrics}).}
\label{tab:setting4_full_metrics}
\end{table*}

\begin{table*}[t]\centering
\setlength{\tabcolsep}{3.5pt}\small
\begin{tabular}{l l r r r r r r r}
\toprule
Disease & Open Targets ID & $|\mathcal{P}_d|$ & \multicolumn{2}{c}{NovaRank} & \multicolumn{3}{c}{AUPRC of comparators} & $\Delta$AUPRC \\
\cmidrule(lr){4-5}\cmidrule(lr){6-8}
 & & & FE@1\% & AUPRC & Popularity & HPO & GPT-4o & vs.\ popularity \\
\midrule
major depressive disorder & MONDO\_0002009 & 150 & 43.3 & 0.364 & 0.133 & 0.014 & 0.171 & +0.230 \\
developmental and epileptic encephalopat & MONDO\_0100620 & 150 & 35.7 & 0.303 & 0.085 & 0.198 & 0.163 & +0.218 \\
type 2 diabetes mellitus & MONDO\_0005148 & 150 & 27.3 & 0.254 & 0.051 & 0.009 & 0.134 & +0.204 \\
type 1 diabetes mellitus & MONDO\_0005147 & 150 & 27.8 & 0.266 & 0.083 & 0.043 & 0.032 & +0.183 \\
bipolar disorder & MONDO\_0004985 & 150 & 37.3 & 0.278 & 0.133 & 0.009 & 0.065 & +0.145 \\
polycystic ovary syndrome & EFO\_0000660 & 150 & 18.8 & 0.155 & 0.045 & 0.030 & 0.125 & +0.110 \\
epilepsy & EFO\_0000474 & 150 & 24.3 & 0.153 & 0.045 & 0.251 & 0.229 & +0.108 \\
essential tremor & EFO\_0003108 & 150 & 24.7 & 0.152 & 0.049 & 0.021 & 0.041 & +0.103 \\
cerebral palsy & EFO\_1000632 & 150 & 31.2 & 0.152 & 0.082 & 0.031 & 0.043 & +0.070 \\
migraine disorder & MONDO\_0005277 & 150 & 30.2 & 0.172 & 0.115 & 0.009 & 0.077 & +0.057 \\
schizophrenia & MONDO\_0005090 & 150 & 26.3 & 0.114 & 0.062 & 0.032 & 0.050 & +0.052 \\
ovarian cancer & MONDO\_0008170 & 150 & 24.3 & 0.164 & 0.125 & 0.281 & 0.247 & +0.038 \\
atrial fibrillation & EFO\_0000275 & 150 & 18.7 & 0.085 & 0.051 & 0.182 & 0.164 & +0.034 \\
rheumatoid arthritis & EFO\_0000685 & 150 & 20.9 & 0.085 & 0.056 & 0.118 & 0.136 & +0.029 \\
obesity & EFO\_0001073 & 150 & 21.6 & 0.091 & 0.069 & 0.016 & 0.113 & +0.022 \\
Parkinson disease & MONDO\_0005180 & 150 & 26.5 & 0.119 & 0.097 & 0.163 & 0.109 & +0.022 \\
narcolepsy & MONDO\_0021107 & 150 & 15.1 & 0.042 & 0.025 & 0.046 & 0.043 & +0.017 \\
Alzheimer disease & MONDO\_0004975 & 150 & 18.0 & 0.068 & 0.057 & 0.069 & 0.126 & +0.011 \\
psoriasis & EFO\_0000676 & 150 & 17.8 & 0.077 & 0.067 & 0.072 & 0.138 & +0.011 \\
prostate cancer & MONDO\_0008315 & 150 & 18.8 & 0.091 & 0.082 & 0.128 & 0.120 & +0.009 \\
atopic eczema & EFO\_0000274 & 150 & 9.8 & 0.043 & 0.036 & 0.039 & 0.047 & +0.008 \\
breast cancer & MONDO\_0007254 & 150 & 22.4 & 0.154 & 0.146 & 0.156 & 0.157 & +0.008 \\
Ischemic stroke & HP\_0002140 & 150 & 10.7 & 0.044 & 0.038 & 0.025 & 0.060 & +0.006 \\
hypertension & EFO\_0000537 & 150 & 15.3 & 0.053 & 0.047 & 0.039 & 0.067 & +0.005 \\
Crohn's disease & EFO\_0000384 & 149 & 21.5 & 0.090 & 0.085 & 0.008 & 0.109 & +0.005 \\
glaucoma & MONDO\_0005041 & 150 & 6.3 & 0.028 & 0.025 & 0.065 & 0.089 & +0.004 \\
idiopathic pulmonary fibrosis & EFO\_0000768 & 150 & 2.0 & 0.015 & 0.015 & 0.095 & 0.081 & +0.000 \\
celiac disease & EFO\_0001060 & 150 & 8.1 & 0.025 & 0.028 & 0.020 & 0.061 & -0.002 \\
autism spectrum disorder & EFO\_0003756 & 150 & 9.1 & 0.036 & 0.040 & 0.061 & 0.140 & -0.004 \\
motor neuron disease & EFO\_0003782 & 150 & 8.5 & 0.041 & 0.046 & 0.248 & 0.230 & -0.005 \\
macular degeneration & EFO\_0009606 & 150 & 1.3 & 0.010 & 0.016 & 0.110 & 0.122 & -0.006 \\
osteoporosis & EFO\_0003882 & 150 & 3.8 & 0.026 & 0.038 & 0.034 & 0.106 & -0.012 \\
systemic lupus erythematosus & MONDO\_0007915 & 150 & 5.3 & 0.021 & 0.034 & 0.211 & 0.088 & -0.013 \\
heart failure & EFO\_0003144 & 150 & 12.7 & 0.041 & 0.056 & 0.015 & 0.060 & -0.014 \\
ulcerative colitis & EFO\_0000729 & 150 & 15.0 & 0.064 & 0.079 & 0.029 & 0.078 & -0.014 \\
multiple sclerosis & MONDO\_0005301 & 150 & 11.7 & 0.053 & 0.067 & 0.017 & 0.040 & -0.015 \\
glioblastoma & MONDO\_0018177 & 150 & 0.3 & 0.014 & 0.029 & 0.033 & 0.076 & -0.015 \\
lung cancer & MONDO\_0008903 & 150 & 23.3 & 0.129 & 0.145 & 0.105 & 0.261 & -0.016 \\
asthma & MONDO\_0004979 & 150 & 10.9 & 0.028 & 0.045 & 0.025 & 0.070 & -0.017 \\
amyotrophic lateral sclerosis & MONDO\_0004976 & 150 & 9.3 & 0.038 & 0.057 & 0.281 & 0.216 & -0.019 \\
coronary artery disease & EFO\_0001645 & 150 & 6.3 & 0.041 & 0.063 & 0.046 & 0.147 & -0.022 \\
colorectal cancer & MONDO\_0005575 & 150 & 18.2 & 0.094 & 0.119 & 0.285 & 0.269 & -0.026 \\
melanoma & EFO\_0000756 & 150 & 17.3 & 0.067 & 0.108 & 0.205 & 0.252 & -0.042 \\
osteoarthritis & MONDO\_0005178 & 150 & 6.2 & 0.015 & 0.063 & 0.035 & 0.045 & -0.048 \\
endometriosis & EFO\_0001065 & 150 & 1.7 & 0.016 & 0.064 & 0.011 & 0.060 & -0.048 \\
pancreatic neoplasm & EFO\_0003860 & 150 & 20.2 & 0.078 & 0.134 & 0.138 & 0.137 & -0.057 \\
leukemia & EFO\_0000565 & 150 & 2.8 & 0.022 & 0.079 & 0.243 & 0.293 & -0.058 \\
\bottomrule
\end{tabular}
\caption{Per-disease Setting-2 (zero-shot) results for all $47$ diseases, each averaged over the
repeated holdouts in which it was held out, sorted by the margin over the popularity prior. (\appref{sec:perdisease}{M}).}
\label{tab:perdisease}
\end{table*}

\fi%

\end{document}